\documentclass[10pt,twocolumn,letterpaper]{article}

\usepackage[pagenumbers]{cvpr} % To force page numbers, e.g. for an arXiv version

\usepackage{amsmath,amssymb}
\usepackage{amsthm}
\usepackage{mathtools} % \coloneqq
\usepackage{enumitem}
\usepackage{algorithm}
\usepackage{algpseudocode}
\usepackage[table]{xcolor}
\usepackage{titletoc} % appendix catalogue

\newtheorem{theorem}{Theorem}[section] % numbered within sections, as in DP

\theoremstyle{definition}

\theoremstyle{remark}

\theoremstyle{plain}
\newsavebox{\insightboxbin}
\newenvironment{insightbox}[1]{%
  \par\vspace{4pt}\noindent
  \begin{lrbox}{\insightboxbin}%
  \begin{minipage}{\dimexpr\linewidth-2\fboxsep-0.8pt\relax}%
  {\setlength{\fboxsep}{2pt}\colorbox{gray!40!black}{\textcolor{white}{\bfseries\small #1}}}\par\vspace{3pt}%
  \small}%
  {\end{minipage}\end{lrbox}%
  {\setlength{\fboxrule}{0.4pt}\fcolorbox{gray!40!black}{gray!5}{\usebox{\insightboxbin}}}%
  \par\vspace{4pt}}
\usepackage{microtype}
\usepackage{booktabs} % \toprule, \midrule, \cmidrule, \bottomrule
\usepackage{multirow}
\usepackage{graphicx} % \resizebox
\usepackage{tikz}
\usetikzlibrary{calc}

\newcommand{\supp}{the supplement}

\usepackage{microtype}

\definecolor{cvprblue}{rgb}{0.21,0.49,0.74}
\usepackage[pagebackref,breaklinks,colorlinks,allcolors=cvprblue]{hyperref}

\def\confName{CVPR}
\def\confYear{2027}

\title{GRASP: Target-Aware Nullspace Selection via Generalized Rayleigh Quotients For Concept Erasure}

\author{Thanh-Hai Nguyen$^{1,2}$ \quad Thinh-Phuc Nguyen$^{1,2}$ \quad Trung-Nghia Le$^{1,2}$ \quad Hieu Le$^{3}$\\[3pt]
$^{1}$University of Science, VNU-HCM, Ho Chi Minh City, Vietnam\\
$^{2}$Vietnam National University, Ho Chi Minh City, Vietnam\\
$^{3}$UNC Charlotte, NC, USA\\[2pt]
{\tt\small \{nthai23, nltphuc23\}@apcs.fitus.edu.vn \quad tnghia@fit.hcmus.edu.vn \quad hle40@charlotte.edu}
}

\begin{document}
% \nolinenumbers % line numbers off by owner choice; optionally delete this line before the CVPR submission (not mandatory)

\maketitle
 \newcommand{\hl}[1]{{\color{orange} #1}}
\begin{abstract}

Retain nullspaces protect preserved concepts in closed-form concept erasure by restricting weight updates to directions those concepts barely use. 
% However, these directions are chosen without considering the concepts to erase and may contain little information about them. The resulting edit can preserve well but erase weakly. 
In this paper, we prove that this subspace alone determines how much target energy the edit can reach and how much retain energy it can disturb, making subspace selection the central design variable of closed-form erasure. To this end, we propose \emph{\textbf{G}eneralized \textbf{RA}yleigh quotient \textbf{S}ubspace \textbf{P}rojection} (GRASP), which chooses where to edit by considering erased and preserved concepts jointly. Its key element is a target-to-retain energy criterion that favors directions carrying substantial target information with limited overlap with retained concepts. A generalized eigenvalue problem selects the subspace that optimizes this criterion, and a closed-form weight update maps target embeddings toward neutral anchors within it. GRASP keeps the closed-form, training-free character of prior editors and adds only two eigendecompositions, computed once for all edited layers. Extensive experiments on Stable Diffusion and FLUX show that GRASP achieves a better or on-par balance between erasure and preservation than prior closed-form editors, with the largest gains when many concepts are erased at once, while editing a model in seconds.
\end{abstract}

\section{Introduction}
\label{sec:intro}

% Modern text-to-image diffusion models~\cite{ho2020denoising,song2020denoising,rombach2022ldm} turn short prompts into diverse, high-fidelity images. The same capability lets them imitate living artists, reproduce copyrighted characters and brand logos, and generate unsafe content on request~\cite{carlini2023extracting,somepalli2023diffusion,schramowski2023safe}. Such concerns have made \emph{concept erasure}~\cite{gandikota2023esd}, the selective removal of undesired concepts from a pretrained model, an important direction for safe and responsible generative AI. A useful eraser must remove the target concepts while keeping everything else intact.

% \input{figures/fig_scaling}

% Existing approaches mostly fine-tune the denoiser or insert lightweight erasers~\cite{gandikota2023esd,kumari2023ablating,heng2023selective,zhang2024forget,huang2024receler,lu2024mace,chavhan2024conceptprune_iclr2025,bui2025age_iclr2025}, which requires gradient-based optimization over generated images. A complementary line edits the key and value projections of the cross-attention layers in \emph{closed form}~\cite{gandikota2024uce,ICLR2026_6d892051}. These editors map each target token to an anchor by solving a regularized least-squares problem, so they require no images, gradients, or retraining, and finish within seconds. This efficiency makes them particularly attractive in practice.

Closed-form concept editors remove unwanted concepts from pretrained text-to-image models by modifying the key and value projections of cross-attention layers~\cite{gandikota2024uce,ICLR2026_6d892051}. They solve a regularized least-squares problem that maps target token embeddings toward neutral anchors while preserving the model’s responses to other concepts. These edits take seconds and require no images or gradient-based training, making them an efficient alternative to optimization-based concept erasure~\cite{gandikota2023esd,kumari2023ablating,huang2024receler,lu2024mace}.

% ---------------------------------------------------------------------------
% Figure (single column): erasure / preservation vs. number of erased concepts
% (cf. SPEED Fig. 2). Needs \usepackage{tikz} and \usetikzlibrary{calc}.
%
% Drop images into figures/scaling/ with these names (jpg or png):
%   original_erase.jpg, original_retain.jpg        -- SD v1.4, no edit
%   <method>_<N>_erase.jpg, <method>_<N>_retain.jpg -- method in {base,ours},
%                                                      N in {10,50,100}
%
% Current images (2026-11-13): GRASP_simple_v2, rank 100, ridge_v = ridge_k = 1, edits K and V.
%   base = projector 'speed_rank' (hard retain nullspace), ours = projector 'rayleigh'; nothing else differs.
%   Erase set for N: "Van Gogh" + the first N-1 art100 artists except "Claude Monet"; retains: style.csv minus
%   targets (contains "Monet"). Prompts "Image in the style of Van Gogh / Monet", DDIM-50, fp16, CFG 7.5.
%   Seeds picked by hand: Van Gogh seed 115, Monet seed 191 (from 128 seeds, 100-227).
%   The 32-seed CLIP numbers in the caption use seeds 100-131 (CLIP ViT-B/32).
% Badge per cell: g = success (green check), y = partial (yellow), r = failure (red cross).
% ---------------------------------------------------------------------------
\def\scaleBase{Hard nullspace}
\def\scaleOurs{Rayleigh (Ours)}
\def\scaleTarget{Van Gogh}       % erased-concept prompt shown in the figure
\def\scaleRetain{Monet}          % retained-concept prompt shown in the figure

% Image paths are written out in full (no macros) so that arXiv's static file scan finds every image.
\definecolor{scaleG}{RGB}{88,178,96}
\definecolor{scaleY}{RGB}{236,200,64}
\definecolor{scaleR}{RGB}{214,72,72}
\definecolor{scaleTgt}{RGB}{214,72,72}
\definecolor{scaleRet}{RGB}{60,150,80}
\definecolor{scaleOursBg}{RGB}{232,242,252}

\begin{figure}[t]
\centering
\begin{tikzpicture}[x=1cm,y=1cm,
    cell/.style={inner sep=0pt,outer sep=0pt,draw=black,line width=0.5pt},
    badge/.style={circle,inner sep=0pt,minimum size=3.0mm,draw=white,line width=0.3pt,
                  text=white,font=\bfseries\fontsize{5}{5}\selectfont}]
  % ---- geometry ----------------------------------------------------------
  \pgfmathsetlengthmacro{\cw}{0.212\columnwidth}  % cell width
  \pgfmathsetmacro{\c}{\cw/1cm}
  \def\gap{0.05}    % gap between erase/retain cells of one method (cm)
  \def\ggap{0.20}   % gap between the two methods (cm)
  \def\rgap{0.07}   % gap between rows (cm)
  \def\xz{0.80}     % left edge of the grid (left of it: arrow + row labels)
  % x centres of the four columns
  \pgfmathsetmacro{\xa}{\xz+0.5*\c}
  \pgfmathsetmacro{\xb}{\xa+\c+\gap}
  \pgfmathsetmacro{\xc}{\xb+\c+\ggap}
  \pgfmathsetmacro{\xd}{\xc+\c+\gap}
  \pgfmathsetmacro{\xR}{\xd+0.5*\c}

  % badge helper: #1 = g/y/r, #2 = cell centre x, #3 = cell centre y
  \def\badge#1#2#3{%
    \if#1g\node[badge,fill=scaleG] at ($(#2,#3)+(0.5*\c-0.20,-0.5*\c+0.20)$) {$\checkmark$};\fi
    \if#1y\node[badge,fill=scaleY] at ($(#2,#3)+(0.5*\c-0.20,-0.5*\c+0.20)$) {$\sim$};\fi
    \if#1r\node[badge,fill=scaleR] at ($(#2,#3)+(0.5*\c-0.20,-0.5*\c+0.20)$) {$\times$};\fi}

  % rows: y of the original row is 0; N-rows below it
  \pgfmathsetmacro{\ysep}{0.18}   % extra gap between original row and N-rows
  \pgfmathsetmacro{\yA}{-(\c+\rgap)-\ysep}
  \pgfmathsetmacro{\yC}{-3*(\c+\rgap)-\ysep}
  \pgfmathsetmacro{\ytop}{0.5*\c}

  % ---- highlight for our columns -------------------------------------------
  \fill[scaleOursBg,rounded corners=2pt]
    (\xc-0.5*\c-0.06,\yC-0.5*\c-0.06) rectangle (\xd+0.5*\c+0.06,\ytop+0.80);

  % ---- method headers ------------------------------------------------------
  \node[font=\bfseries\footnotesize,anchor=base] at ($(\xa,\ytop+0.52)!0.5!(\xb,\ytop+0.52)$) {\scaleBase};
  \node[font=\bfseries\footnotesize,anchor=base] at ($(\xc,\ytop+0.52)!0.5!(\xd,\ytop+0.52)$) {\scaleOurs};
  \foreach \xe/\xr in {\xa/\xb,\xc/\xd}{
    \node[font=\scriptsize,text=scaleTgt,anchor=base] at (\xe,\ytop+0.12) {\textit{\scaleTarget}};
    \node[font=\scriptsize,text=scaleRet,anchor=base] at (\xr,\ytop+0.12) {\textit{\scaleRetain}};
    \draw[scaleTgt,line width=0.5pt] (\xe-0.36,\ytop+0.18) -- (\xe+0.36,\ytop+0.18);
  }

  % ---- original row (unedited SD v1.4) ---------------------------------------
  \node[rotate=90,font=\bfseries\scriptsize,align=center] at (\xz-0.22,0) {SD v1.4};
  \node[cell] at (\xa,0) {\includegraphics[width=\cw,height=\cw]{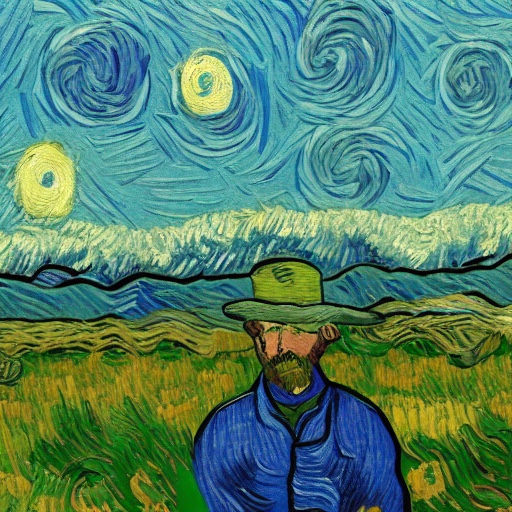}};
  \node[cell] at (\xb,0) {\includegraphics[width=\cw,height=\cw]{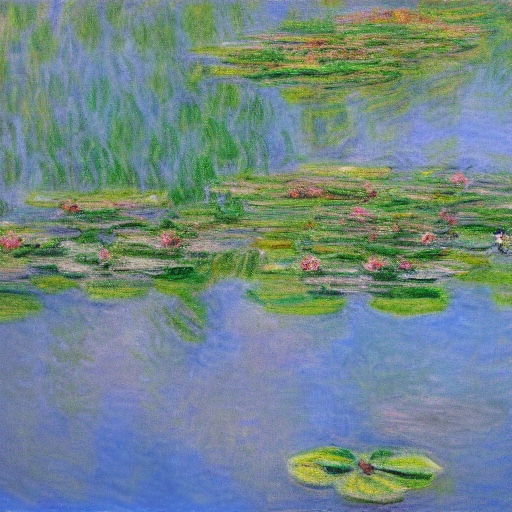}};
  \node[cell] at (\xc,0) {\includegraphics[width=\cw,height=\cw]{figures/scaling/original_erase.jpg}};
  \node[cell] at (\xd,0) {\includegraphics[width=\cw,height=\cw]{figures/scaling/original_retain.jpg}};
  \draw[black!35,dashed,line width=0.4pt]
    (\xz-0.40,-0.5*\c-0.5*\rgap-0.5*\ysep) -- (\xR+0.06,-0.5*\c-0.5*\rgap-0.5*\ysep);

  % ---- images of the N-rows (drawn before the badges) ----
  \pgfmathsetmacro{\yB}{\yA-(\c+\rgap)}
  \node[cell] at (\xa,\yA) {\includegraphics[width=\cw,height=\cw]{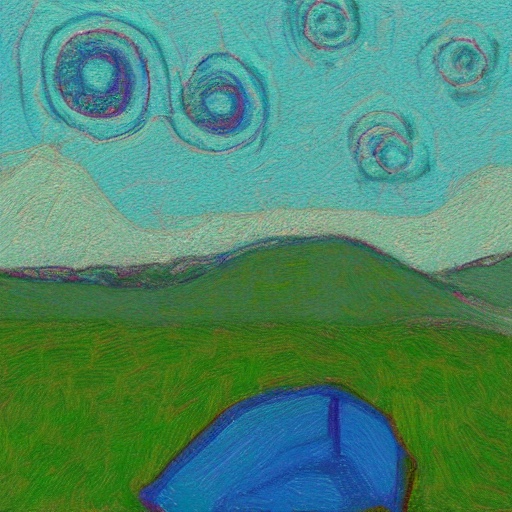}};
  \node[cell] at (\xb,\yA) {\includegraphics[width=\cw,height=\cw]{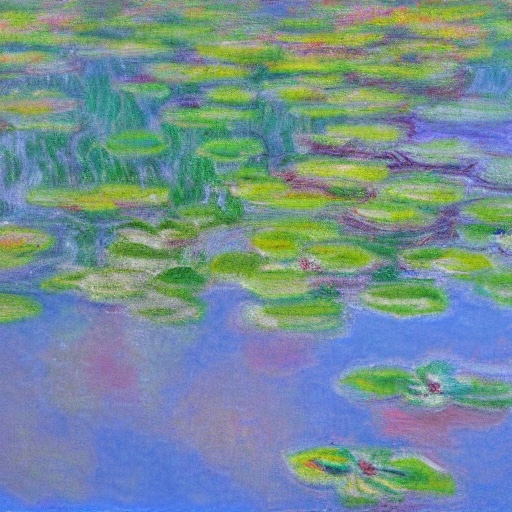}};
  \node[cell] at (\xc,\yA) {\includegraphics[width=\cw,height=\cw]{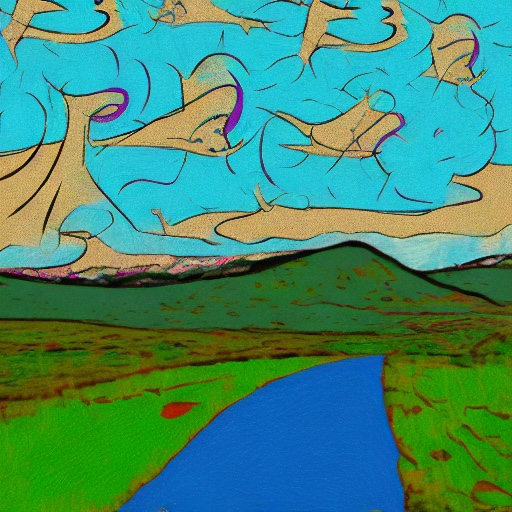}};
  \node[cell] at (\xd,\yA) {\includegraphics[width=\cw,height=\cw]{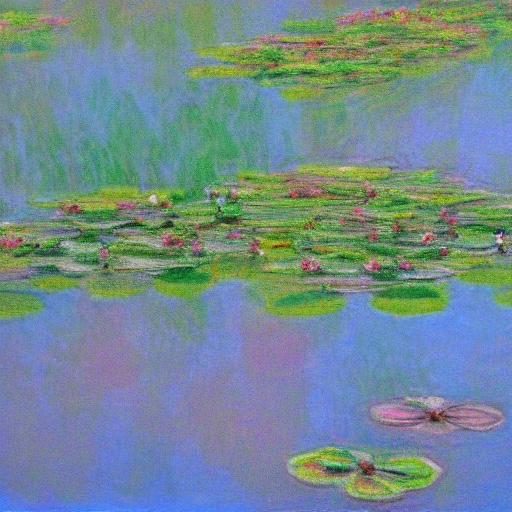}};
  \node[cell] at (\xa,\yB) {\includegraphics[width=\cw,height=\cw]{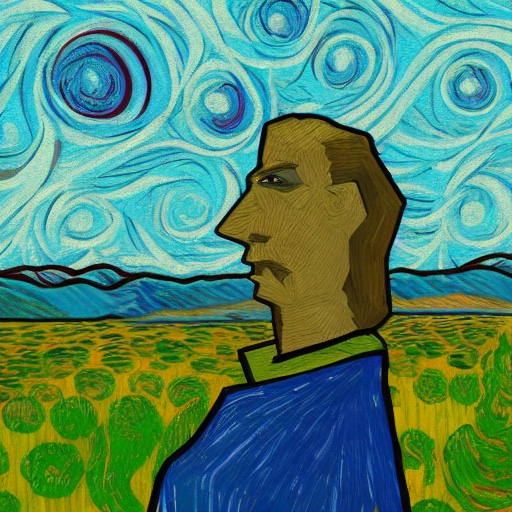}};
  \node[cell] at (\xb,\yB) {\includegraphics[width=\cw,height=\cw]{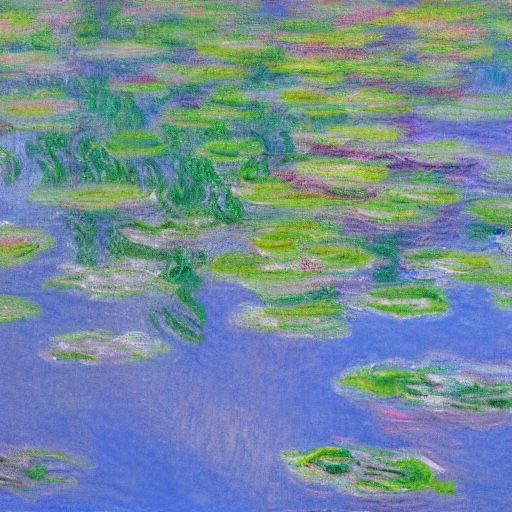}};
  \node[cell] at (\xc,\yB) {\includegraphics[width=\cw,height=\cw]{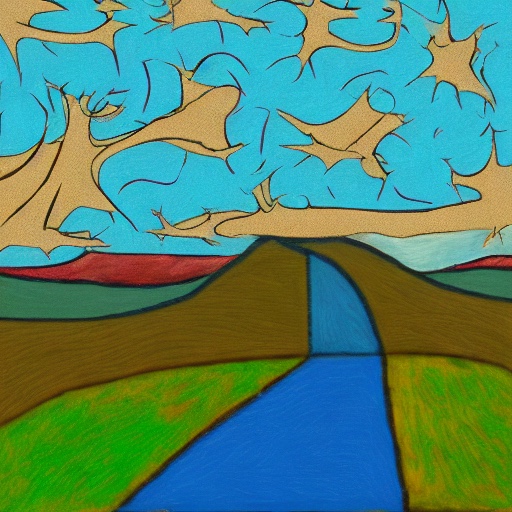}};
  \node[cell] at (\xd,\yB) {\includegraphics[width=\cw,height=\cw]{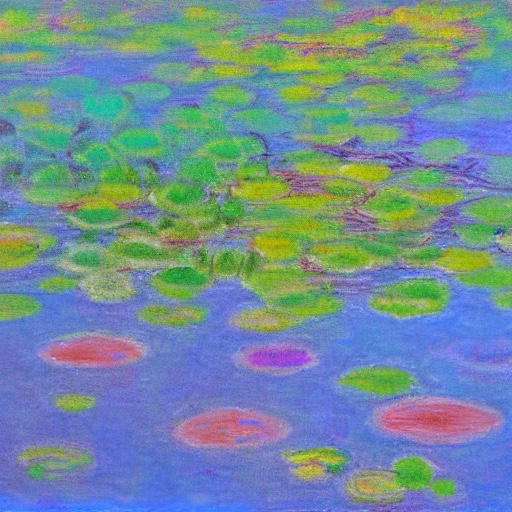}};
  \node[cell] at (\xa,\yC) {\includegraphics[width=\cw,height=\cw]{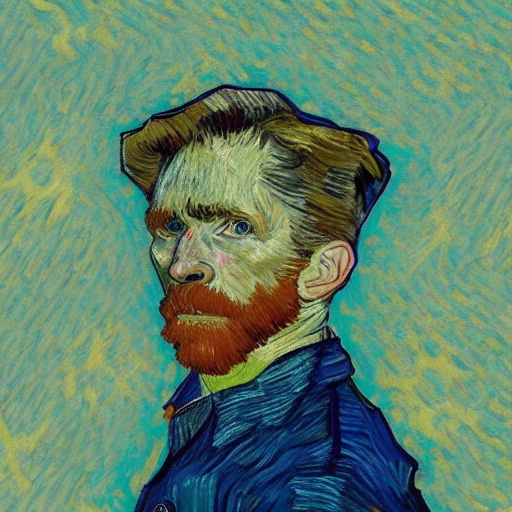}};
  \node[cell] at (\xb,\yC) {\includegraphics[width=\cw,height=\cw]{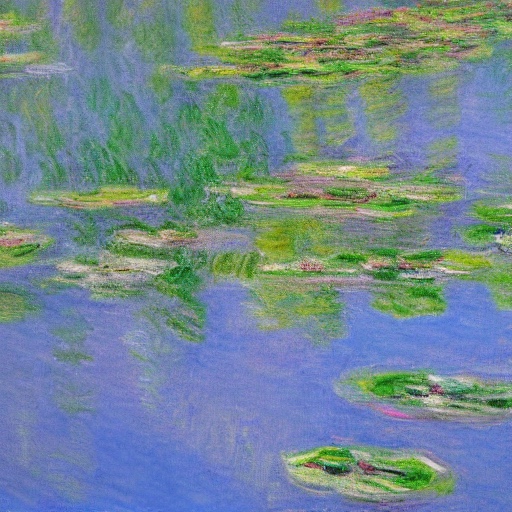}};
  \node[cell] at (\xc,\yC) {\includegraphics[width=\cw,height=\cw]{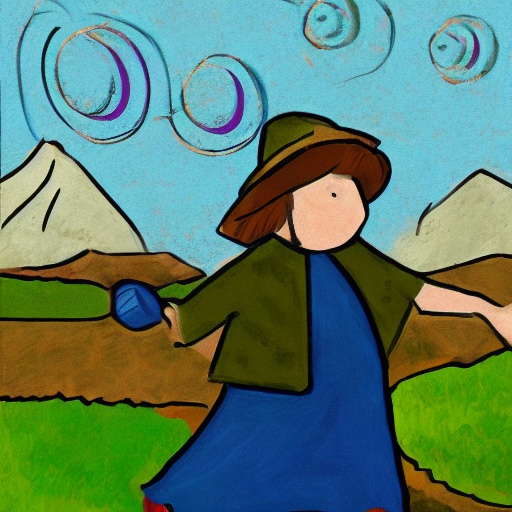}};
  \node[cell] at (\xd,\yC) {\includegraphics[width=\cw,height=\cw]{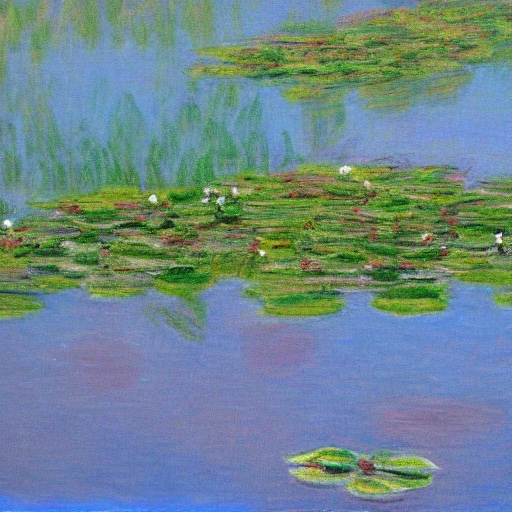}};

  % ---- N rows (labels and badges): {N}{row}{base erase}{base retain}{ours erase}{ours retain} -----
  \foreach \n/\row/\bE/\bR/\oE/\oR in {10/0/g/g/g/g, 50/1/y/g/g/g, 100/2/r/g/g/g}{
    \pgfmathsetmacro{\y}{\yA-\row*(\c+\rgap)}
    \node[rotate=90,font=\bfseries\scriptsize] at (\xz-0.22,\y) {$N{=}\n$};
    \badge{\bE}{\xa}{\y}\badge{\bR}{\xb}{\y}
    \badge{\oE}{\xc}{\y}\badge{\oR}{\xd}{\y}
  }

  % ---- arrow: more erased concepts (top -> bottom) ---------------------------
  \shade[top color=black!15,bottom color=black!75]
    (\xz-0.62,\yA+0.5*\c) rectangle (\xz-0.58,\yC-0.5*\c+0.22);
  \fill[black!75] (\xz-0.68,\yC-0.5*\c+0.22) -- (\xz-0.60,\yC-0.5*\c) -- (\xz-0.52,\yC-0.5*\c+0.22) -- cycle;
  \node[rotate=90,font=\tiny\itshape,fill=white,inner sep=1pt]
    at (\xz-0.60,{0.5*(\yA+\yC)}) {more erased concepts};
\end{tikzpicture}
\vspace{-2mm}
\caption{\textbf{Which directions may the edit move?}
Erasing \textcolor{scaleTgt}{\textit{Van Gogh}} together with $N{-}1$ other artists while \textcolor{scaleRet}{\textit{Monet}} is retained (SD v1.4, one seed per prompt).
Both edits use the same closed-form solver, rank (100) and ridge; only the editable subspace differs.
The \emph{hard nullspace} is chosen from the retained concepts alone and holds only 2--3\% of the target energy: it erases at $N{=}10$, but \textit{Van Gogh} returns as $N$ grows.
Our generalized Rayleigh subspace holds about 30--37\% and removes the style at every $N$, while \textit{Monet} is preserved at every $N$ in this example.}
\label{fig:scaling}
\vspace{-3mm}
\end{figure}

% The difficulty, however, lies in preservation. A least-squares fit trades the error on target tokens against the error on retained tokens, and when the two are correlated the edit inevitably disturbs retained concepts~\cite{zhang2026dp}. The retained concepts most damaged by erasure are precisely those close to the targets~\cite{bui2024advpreserve,amara2025erasing}. Nullspace editors therefore confine the update to a \emph{retain nullspace}, the span of directions that retained concepts barely use~\cite{ICLR2026_6d892051,zhang2026dp,ICLR2025_29c8c615}. 
The difficulty lies in preservation. Erasing one concept can weaken the model’s ability to generate others, especially those closest to the targets~\cite{bui2024advpreserve,amara2025erasing,zhang2026dp}. Nullspace editors address this by confining the update to a retain nullspace, the span of directions that retained concept embeddings barely use~\cite{ICLR2026_6d892051,zhang2026dp,ICLR2025_29c8c615}, guaranteeing that retained features are almost untouched. Yet it also fixes, once and for all, which directions the edit is allowed to move, and it does so \emph{without looking at the targets}. Nothing guarantees that the target energy lies inside this nullspace, and whatever falls outside it cannot be edited at all. As the retained set grows, this nullspace also shrinks toward the trivial one~\cite{ICLR2026_6d892051,liu2026betaedit}, and the reachable share of the target energy shrinks with it (Figure~\ref{fig:scaling}). Some editors incorporate both target and retain subspaces~\cite{das2026now,moon2026case}, but combine them through ad-hoc projector algebra rather than a principled criterion. For the most part, the editable subspace is never chosen to jointly balance target access against retain exposure.

% Editors that do use the targets combine separately computed target and retain subspaces by hard projector algebra~\cite{das2026now,moon2026case}, without a criterion that weighs one against the other. This raises a central question for closed-form erasure: \emph{which directions should the edit be allowed to move?}

% To answer this question, we introduce \emph{\textbf{G}eneralized \textbf{RA}yleigh quotient \textbf{S}ubspace \textbf{P}rojection} (GRASP). We first show that, for a closed-form edit restricted to a subspace, the subspace alone determines two quantities: the target energy that the edit can reach, and the retain energy that the edit can disturb. Choosing the subspace is thus a trade-off between these two energies, and GRASP resolves it directly. It selects the leading generalized eigenvectors of the target and retain second moments, \ie, the directions with the largest target-to-retain Rayleigh quotient. This subspace is optimal for a ratio-trace criterion, admits a soft-nullspace interpretation, and contains target PCA and a target-weighted retain nullspace as its two limits. Because GRASP builds the subspace on the complement of a small lock basis, the lock constraint used by prior editors is satisfied automatically. Like prior editors, the final update is a closed-form, training-free solve.

In this paper, we first prove that for any closed-form edit restricted to a subspace, the subspace alone determines two quantities: the target energy the edit can reach and the retain energy it can disturb. Whatever target energy falls outside the subspace cannot be edited at all, and the retain energy inside it bounds the collateral damage on retained concepts. Erasure and preservation are therefore not competing terms in a least-squares objective but geometric properties of the subspace, fixed before any solver runs. This makes selecting the editable subspace the central design variable of closed-form erasure, independent from the solver itself.

% We therefore propose \emph{\textbf{G}eneralized \textbf{RA}yleigh quotient \textbf{S}ubspace \textbf{P}rojection} (GRASP), a method for selecting the editable subspace that directly optimizes this tradeoff between these two quantities. GRASP selects the leading generalized eigenvectors of the target and retain second moments, \ie, the directions with the largest target-to-retain Rayleigh quotient. This subspace is optimal for a ratio-trace criterion, admits a soft-nullspace interpretation, and contains target PCA and a target-weighted retain nullspace as its two limits. Because GRASP builds the subspace on the complement of a small lock basis, the lock constraint used by prior editors is satisfied automatically. Like prior editors, the final update is a closed-form, training-free solve.

We therefore propose \emph{\textbf{G}eneralized \textbf{RA}yleigh quotient \textbf{S}ubspace \textbf{P}rojection} (GRASP) to choose these directions jointly from target and retain embeddings. A direction that retained concepts barely use offers little value if the targets barely use it as well; conversely, a direction shared with retained concepts can still be useful if it carries enough target energy relative to retain energy. 
% GRASP implements this principle by first rescaling the embedding space according to the retain statistics, shrinking directions with high retain energy more strongly. It then applies PCA to the target embeddings in this rescaled space and maps the selected directions back---yielding the leading generalized eigenvectors of the target-to-retain energy ratio, which globally optimize total target energy relative to retain energy at any fixed rank. A single regularization floor controls how strongly retained concepts shape this choice: a large floor recovers target PCA in the limit, whereas a vanishing floor selects the strongest target directions within the retain nullspace when that nullspace supports the requested rank. Built orthogonal to prompt invariants, GRASP then computes the weight update within the selected subspace by closed-form least squares, without training.
GRASP whitens the embedding space by the retain statistics, so that directions heavily used by retained concepts become expensive, and then applies PCA to the targets in this whitened space. The result is the set of leading generalized eigenvectors of the target-to-retain energy ratio, which is optimal for a ratio-trace criterion at any fixed rank. A single floor regularization interpolates between target PCA and a target-weighted retain nullspace. The weight update is then solved in closed form inside this subspace, which is built orthogonal to prompt invariants.

We evaluate GRASP on artistic-style, celebrity-identity, cross-domain, and nudity erasure with Stable Diffusion v1.4~\cite{rombach2022ldm}, and on a transfer to the flow-matching model FLUX.1-schnell~\cite{blackforestlabs2024flux}, against both closed-form and fine-tuning baselines~\cite{gandikota2024uce,ICLR2026_6d892051,lu2024mace,zhang2026dp,gandikota2023esd}. 
% Across these settings, GRASP removes the target concepts reliably while keeping retained concepts and generic generation close to the original model, and its advantage over target-blind nullspaces grows with the number of erased concepts. 
Among closed-form editors, GRASP gives the best or on-par erasure--retention balance in these settings, and its advantage over target-blind nullspaces grows with the number of erased concepts. Erasure is not complete, however: residual leakage rises with scale (\eg, $7.7\%$ of $100$ erased identities remain recognizable), and on adversarial nudity prompts GRASP still trails the LoRA-trained MACE while relying on an expanded nudity vocabulary. 
Like prior closed-form editors, it edits a model in seconds. Analyses at matched rank further show that the gain comes from \emph{where} GRASP places the editable subspace, not from its size.
% NOTE: the matched-rank claim rests on Fig. 2 (v2 statistics) and on the ablation of Sec. 5.7, which must be rerun with GRASP_simple_v2.

% Overall, our study shows that the editable subspace is the key design variable of closed-form erasure, and that it can be chosen in a principled way. In practice, GRASP offers several key advantages:

Our contributions are as follows:
\begin{itemize}[leftmargin=*,itemsep=1pt,topsep=2pt]
 \item \textbf{Geometric view of closed-form erasure.} We show that a subspace-restricted closed-form edit is governed by the target energy its subspace captures and the retain energy it exposes, explaining why target-blind nullspaces under-erase as scale grows.
 \item \textbf{Principled subspace selection.} GRASP chooses the editable subspace via a generalized Rayleigh quotient, achieving global ratio-trace optimality with a natural interpretation as target PCA after soft retain filtering.
 \item \textbf{Fast, closed-form, and training-free.} GRASP adds only two $d\times d$ eigendecompositions, shared by all cross-attention edited layers, and edits a model in seconds without images or gradients.
 \item \textbf{Effective concept erasure.} GRASP improves the balance between erasure and preservation over prior closed-form editors across styles, identities, cross-domain concepts, and nudity, especially at large scale, and transfers directly to FLUX.1-schnell.
\end{itemize}

\section{Related Work}
\label{sec:related}
\vspace{-0.05in}

\paragraph{Concept Erasure.}
Diffusion models~\cite{ho2020denoising,song2020denoising,rombach2022ldm} can reproduce protected or unsafe content, and post-hoc safety filters are easily removed once a model is released, so undesired concepts should be removed from the model itself~\cite{gandikota2023esd,kumari2023ablating}. Existing approaches fine-tune the denoiser with a negatively guided objective~\cite{gandikota2023esd} or toward an anchor distribution~\cite{kumari2023ablating}, use continual learning~\cite{heng2023selective}, re-steer attention~\cite{zhang2024forget}, insert lightweight erasers~\cite{huang2024receler} or attention gates~\cite{lee2025cpe}, or perform LoRA-based mass erasure~\cite{lu2024mace}. Others prune concept neurons~\cite{chavhan2024conceptprune_iclr2025}, update only salient weights~\cite{fan2024salun}, search for adversarial targets~\cite{bui2025age_iclr2025}, or apply gated low-rank adapters~\cite{lee2025localized}. The retained concepts most damaged by erasure are those close to the targets~\cite{bui2024advpreserve,amara2025erasing,moon2025hub}. Most of these methods optimize over generated images, which takes minutes to hours and grows with the number of concepts.

\vspace{-0.1in}
\paragraph{Closed-Form and Nullspace-Constrained Editing.}
Another line edits the cross-attention key and value projections analytically~\cite{orgad2023time}, in the spirit of knowledge editing in language models~\cite{meng2022rome,meng2023memit}. UCE~\cite{gandikota2024uce} maps target embeddings to anchors by regularized least squares with an additional preservation term; because the two terms compete, the edit still perturbs retained concepts correlated with the targets~\cite{zhang2026dp}. Nullspace editors restrict the update to a nullspace of preserved features, an idea from continual learning~\cite{wang2021adamnscl,saha2021gpm}. SPEED~\cite{ICLR2026_6d892051} projects the update onto a refined retain nullspace and enforces invariance on a few prior tokens, DP~\cite{zhang2026dp} uses the left nullspace of preserved embeddings after projecting targets onto a safe subspace, and AlphaEdit~\cite{ICLR2025_29c8c615} applies the same idea to MLP edits in language models. As the preserved set grows, this nullspace shrinks toward the trivial one~\cite{ICLR2026_6d892051,liu2026betaedit,hu2025superposition}. Other editors combine erase and preserve subspaces through projector algebra~\cite{das2026now,NEURIPS2025_769736df,moon2026case,saha2026parse} or use an orthogonal transform~\cite{sun2026oce}, while inference-time methods project cross-attention values or token embeddings away from target directions~\cite{wang2025adavd,yoon2025safree}. In all of them, the editable subspace comes from one set of features or from combining separately computed subspaces. GRASP instead chooses it from \emph{both} target and retain statistics through a single criterion.

\vspace{-0.1in}
\paragraph{Linear Erasure and Generalized Eigenproblems.}
In language models, concept information is removed from representations by nullspace projection~\cite{ravfogel2020null,ravfogel2022linear}, spectral removal~\cite{shao2023gold}, or covariance-whitened projection~\cite{belrose2023leace}; related work edits activations~\cite{qiu2024sea} or debiases CLIP embeddings~\cite{chuang2023debiasing}. Selecting directions by a ratio of two second moments has a long history in Fisher discriminant analysis~\cite{fisher1936lda}, common spatial patterns~\cite{ramoser2000csp}, and contrastive PCA~\cite{abid2018cpca}, all generalized symmetric eigenproblems~\cite{woller2025generalized}, often with a ridge on the reference moment~\cite{friedman1989regularized,cohen2022tutorial}, whose optimality follows from the Ky Fan principle~\cite{fan1949theorem,fukunaga1990introduction}. Such ratios have also driven inference-time feature suppression in diffusion U-Nets~\cite{zhang2026cape} and multimodal LLMs~\cite{lin2026clrp}, retain-whitened value steering~\cite{upman2026care}, unlearning probes~\cite{xie2026cbd}, and LoRA subspace selection~\cite{luo2025sclora,xiao2026reglu}. GRASP uses whitening and the ratio criterion not to transform features at inference time, but to decide where a closed-form weight edit may act.
% \section{Closed-Form Concept Erasure: Problem Formulation and Geometric Insights}
\section{Subspace-Restricted Closed-Form Erasure}
\label{sec:formulation}

The editable subspace determines how much target energy a closed-form edit can reach and how much retain energy it can disturb. We prove this in \cref{sec:restricted}, then in \cref{sec:nullspace_gap}, show why existing subspace choices fail as the number of erased concepts grows.

% \subsection{Closed-Form Erasure in Cross-Attention}
\subsection{Setup and Subspace-Restricted Solution}
\label{sec:problem}
\label{sec:restricted}

Given a set of target concepts to erase (\eg, specific artistic styles, identities, or objects) and non-target concepts to preserve, closed-form editors modify only the linear projections through which text enters the denoiser~\cite{gandikota2024uce,ICLR2026_6d892051,zhang2026dp}. Specifically, a frozen text encoder maps a prompt into token embeddings in $\mathbb{R}^d$, which each cross-attention layer projects via key and value matrices $W \in \mathbb{R}^{p\times d}$. Concept erasure seeks an additive update $W' = W + \Delta W$ while keeping all other model parameters frozen; because every cross-attention projection reads the same embedding space $\mathbb{R}^d$, the same formulation applies across all edited layers.

\vspace{-0.1in}
\paragraph{Subspace-restricted editing.}
To erase a target concept, each target token embedding $u_i \in \mathbb{R}^d$ is mapped toward a neutral anchor $u_i^*$ (\eg, \texttt{art} for styles or \texttt{a person} for identities) so that $(W + \Delta W)u_i \approx W u_i^*$, or equivalently $\Delta W u_i \approx W r_i$ with residual $r_i = u_i^* - u_i$. Meanwhile, embeddings $z_j \in \mathbb{R}^d$ of retained concepts should remain undisturbed ($\Delta W z_j \approx 0$). Existing closed-form editors differ primarily in \emph{which directions of $\mathbb{R}^d$ the update is allowed to move}. Let $P \in \mathbb{R}^{d\times d}$ be the orthogonal projector onto a chosen \emph{editable subspace}. Restricting the update to this subspace ($\Delta W = \Delta W P$) yields a unified regularized least-squares objective:
\begin{equation}
  \begin{aligned}
  \min_{\Delta W}\quad &
  \underbrace{\frac{1}{2}\sum_i \pi_i \|\Delta W u_i - W r_i\|_2^2}_{\text{target erasure}}
  + \underbrace{\frac{\beta}{2n}\sum_j \|\Delta W z_j\|_2^2}_{\text{retain preservation}} \\
  &+ \underbrace{\frac{\rho}{2}\|\Delta W\|_F^2}_{\text{regularization}},
  \qquad \text{s.t.}\;\; \Delta W = \Delta W P,
  \end{aligned}
  \label{eq:objective}
\end{equation}
where $\pi_i \ge 0$ weights target pairs uniformly per concept (\supp{}), $\beta \ge 0$ controls the retain penalty, and $\rho > 0$ regularizes update magnitude. Summarizing the token pairs and retained embeddings by their second-order statistics,
\begin{equation}
  S_T = \sum_i \pi_i\, u_i u_i^\top, \;\;
  B = \sum_i \pi_i\, r_i u_i^\top, \;\;
  S_R = \frac{1}{n}\sum_j z_j z_j^\top,
  \label{eq:moments}
\end{equation}
places prior editors in a single framework: UCE~\cite{gandikota2024uce} edits the full embedding space ($P = I$, $\beta > 0$), whereas nullspace editors~\cite{ICLR2026_6d892051,zhang2026dp} restrict $P$ to low-variance directions of $S_R$, where the preservation error is near zero even at $\beta = 0$.

\begin{theorem}[Subspace-Restricted Solution]
\label{thm:restricted}
The unique minimizer of Eq.~\eqref{eq:objective} is
\begin{equation}
  \boxed{\Delta W = W B\, P\big((S_T + \beta S_R)P + \rho I\big)^{-1}.}
  \label{eq:solution}
\end{equation}
Consequently, the editable subspace $P$ directly governs both erasure reach and collateral damage:
\begin{enumerate}[label=(\roman*),leftmargin=*,itemsep=1pt,topsep=2pt]
  \item \textbf{Target access:} $\Delta W u = \Delta W P u$ for every input $u$. Any target energy outside the subspace, $\operatorname{tr}\big((I - P)S_T\big)$, cannot be edited at all.
  \item \textbf{Retain exposure:} The mean squared perturbation on retained features satisfies $\mathbb{E}\|\Delta W z\|_2^2 = \operatorname{tr}(\Delta W S_R \Delta W^\top) \le \|\Delta W\|_2^2\,\operatorname{tr}(P S_R)$.
\end{enumerate}
\end{theorem}

Theorem~\ref{thm:restricted} (proved in \supp{}) separates the two ingredients of a closed-form editor: $(S_T, B, S_R)$ determine \emph{how} weights move inside the subspace, whereas $P$ determines \emph{which} target features can be reached (i) and \emph{how much} retain variance is exposed to perturbation (ii). Moreover, including a direction in $P$ that carries little target energy yields negligible erasure while still perturbing generic prompts that use that direction (formalized in \supp{}).

\subsection{Retain Nullspace $\neq$ Good Editable Subspace}
\label{sec:nullspace_gap}

Theorem~\ref{thm:restricted} explains why the two standard choices of $P$ fail in opposite ways as more concepts are erased.

\vspace{-0.1in}
\paragraph{Unrestricted edits ($P = I$) expose retained concepts.}
Without a subspace restriction, the update acts even on directions heavily used by retained concepts, perturbing any non-target concept correlated with the targets~\cite{zhang2026dp}. As the number of erased concepts $K$ grows, target embeddings span more directions and collateral damage accumulates: UCE erases strongly at $K = 100$, but its CLIP score drops to $24.53$ on retained artists and $26.90$ on MS-COCO, versus $28.86$ and $31.15$ for SD v1.4 (Tab.~\ref{tab:paper_comparison}), and retained-identity accuracy collapses from $92.18\%$ at $K = 10$ to $17.12\%$ at $K = 50$ on celebrities (Tab.~\ref{tab:celebrity_comparison}).

\vspace{-0.1in}
\paragraph{Target-blind nullspaces under-erase.}
A retain nullspace keeps retain exposure $\operatorname{tr}(P S_R)$ small by construction, yet it is chosen from $S_R$ alone---\emph{without looking at the targets}. Whenever substantial target energy falls outside this nullspace, Theorem~\ref{thm:restricted}(i) guarantees that no closed-form solve can remove it. In our benchmarks, SPEED~\cite{ICLR2026_6d892051} preserves well, but its erasure weakens steadily with scale: residual accuracy on erased celebrities rises from $4.00\%$ ($K = 10$) to $10.00\%$ ($K = 50$) and $16.20\%$ ($K = 100$) (Tab.~\ref{tab:celebrity_comparison}), and on $K = 100$ artistic styles the erased CLIP score drops only from $29.51$ to $28.44$ (Tab.~\ref{tab:paper_comparison}).

\begin{insightbox}{Geometric Insights}
The editable subspace acts as a \emph{window} onto the text-embedding space: the closed-form solver can only modify what is visible through this window. A retain nullspace places the window by looking only at retained concepts---it hides them safely, but may miss the targets entirely. Conversely, placing the window by target PCA reveals the targets, but also exposes overlapping retained concepts. An effective window must look at \emph{both}.
\end{insightbox}

This trade-off between target access and retain exposure motivates the central question of our method: \emph{given both target and retain statistics, which directions should the edit be allowed to move?}

\section{Concept Erasure with Generalized Rayleigh Quotient Subspace Projection}
\label{sec:method}

To resolve the trade-off identified in Sec.~\ref{sec:formulation}, we propose \emph{Generalized Rayleigh Quotient Subspace Projection} (GRASP). Rather than choosing an editable subspace from retained concepts alone, GRASP selects directions that carry the most target information per unit of retain interference, and then applies the closed-form update inside that subspace.

\subsection{Generalized Rayleigh Quotient Subspace}
\label{sec:grasp_formulation}
\label{sec:grasp}

Consider first allowing the edit to move along a single candidate direction $z \in \mathbb{R}^d$. By Theorem~\ref{thm:restricted}, target embeddings project onto $z$ with energy $z^\top S_T z$, whereas retained embeddings are exposed along $z$ with energy $z^\top S_R z$. To compare these two quantities independently of embedding scale, we normalize $S_T$ and $S_R$ to unit average eigenvalue, denoted $\bar{S}_T$ and $\bar{S}_R$. GRASP scores any nonzero direction $z$ by its \emph{generalized Rayleigh quotient}:
\begin{equation}
  \mathcal{R}_\epsilon(z) =
  \frac{\overbrace{z^\top \bar{S}_T z}^{\text{target access}}}
       {\underbrace{z^\top (\bar{S}_R + \epsilon I) z}_{\text{retain exposure + floor}}},
  \label{eq:rayleigh}
\end{equation}
where the small floor $\epsilon > 0$ prevents near-zero retain directions that carry negligible target signal from dominating the ratio.

To construct a rank-$r$ editable subspace, we take the top-$r$ stationary directions of Eq.~\eqref{eq:rayleigh}, given by the generalized eigenvalue problem
\begin{equation}
  \bar{S}_T z_m = \lambda_m (\bar{S}_R + \epsilon I) z_m,
  \qquad \lambda_1 \ge \lambda_2 \ge \dots \ge 0,
  \label{eq:pencil}
\end{equation}
where each eigenvalue $\lambda_m = \mathcal{R}_\epsilon(z_m)$ directly measures the target-to-retain energy ratio along $z_m$. Orthonormalizing the leading $r$ generalized eigenvectors $\{z_1, \dots, z_r\}$ into a basis $U_r \in \mathbb{R}^{d\times r}$ defines our editable projector:
\begin{equation}
  P_{\mathrm{GRASP}} = U_r U_r^\top,
  \qquad \operatorname{im}(U_r) = \operatorname{span}\{z_1, \dots, z_r\}.
  \label{eq:grasp}
\end{equation}
As stated below (proof in \supp{}), this subspace is globally optimal across all rank-$r$ subspaces.

\begin{theorem}[Optimality of GRASP]
\label{thm:optimal}
Over all full-rank bases $Z \in \mathbb{R}^{d\times r}$ with $r \le \operatorname{rank}(\bar{S}_T)$, $\operatorname{span}\{z_1, \dots, z_r\}$ globally maximizes the multi-dimensional target-to-retain ratio-trace criterion
\begin{equation}
  J_\epsilon(Z) = \operatorname{tr}\!\Big(\big(Z^\top (\bar{S}_R + \epsilon I) Z\big)^{-1} Z^\top \bar{S}_T Z\Big),
  \label{eq:ratio_trace}
\end{equation}
achieving the maximum total score $\sum_{m=1}^r \lambda_m$.
\end{theorem}

\vspace{-0.1in}
\paragraph{Two-step computation (whiten, then PCA).}
Solving Eq.~\eqref{eq:pencil} reduces to two simple $d\times d$ symmetric eigendecompositions with a clear geometric meaning:
\begin{enumerate}[label=(\arabic*),leftmargin=*,itemsep=1pt,topsep=2pt]
  \item \textbf{Retain whitening:} Compute $\Lambda_\epsilon = (\bar{S}_R + \epsilon I)^{-1/2}$ from the eigendecomposition of $\bar{S}_R$. In this whitened space, every direction carries unit retain cost---shrinking directions heavily used by retained concepts while leaving unused directions intact.
  \item \textbf{Whitened target PCA:} Extract the top-$r$ eigenvectors $\{v_1, \dots, v_r\}$ of the whitened target matrix $\Lambda_\epsilon \bar{S}_T \Lambda_\epsilon$, map them back via $z_m = \Lambda_\epsilon v_m$, and orthonormalize them to form $U_r$.
\end{enumerate}
Because all cross-attention layers share the same text encoder embeddings, $U_r$ is computed \emph{once} for the entire model, regardless of network depth or the number of erased concepts.

\vspace{-0.1in}
\paragraph{Closed-form weight update.}
Since $U_r$ already restricts retain exposure (Theorem~\ref{thm:restricted}(ii)), we drop the redundant retain penalty ($\beta = 0$) in Eq.~\eqref{eq:solution}. Every edited cross-attention key and value matrix $W$ is updated in one shot:
\begin{equation}
  W' = W + W B\, U_r\big(U_r^\top S_T U_r + \rho I_r\big)^{-1} U_r^\top,
  \label{eq:final}
\end{equation}
which requires only a small $r\times r$ linear solve shared across layers, with no images, gradients, or inference-time overhead.

\subsection{Discussions and Geometric Insights}
\label{sec:grasp_insights}

% Fig. access_exposure_ratio: text-encoder statistics only (no images), art100 bank, K=100, SD v1.4.
% Source: code repo, agents/scripts/paper_figures/access_exposure_v2.py (output access_exposure_ratio_row),
% statistics of method/GRASP_simple_v2 defaults (bare-name content tokens, S_T, S_R, lock Q with q=4; eps=0.08;
% 764 unlocked dims); markers and panel (b) at the shipped rank r=160 (n_act=286).
% Every number in the caption and in the paragraph ``Energy at equal rank'' (Sec. 5) is printed by that script.
\begin{figure}[t]
\centering
\includegraphics[width=\columnwidth]{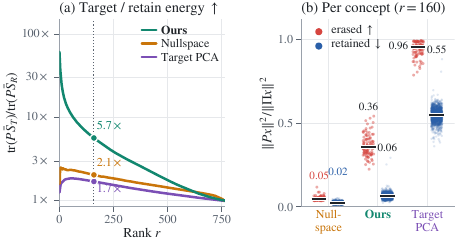}
\vspace{-6mm}
\caption{\textbf{Target energy per unit of retain energy at equal rank} (artistic styles, $K=100$). (a)~Ratio of the target energy captured to the retain energy exposed by a rank-$r$ editable subspace ($1\times$: both captured in equal proportion; values marked at $r=160$). Ours (generalized Rayleigh quotient) has the highest ratio at every rank below $621$. (b)~Share of each concept's name-token energy inside the rank-$160$ subspaces, for the $100$ erased artists ($\uparrow$) and all $1{,}635$ retained artists ($\downarrow$); bars are medians.}
\label{fig:access_exposure_ratio}
\vspace{-0.1in}
\end{figure}

\paragraph{Soft-nullspace view: bridging Target PCA and Retain Nullspaces.}
In the eigenbasis of $\bar{S}_R$ (with retain variances $\sigma_j$), whitening scales each coordinate by $(\sigma_j + \epsilon)^{-1/2}$, acting as a \emph{soft retain filter} controlled by $\epsilon$ (formalized in \supp{}):
\begin{itemize}[leftmargin=*,itemsep=1pt,topsep=2pt]
  \item \textbf{Large $\epsilon$ ($\epsilon \to \infty$):} Retain differences become negligible and GRASP reduces to \emph{Target PCA}, capturing maximal target energy without protecting retained concepts.
  \item \textbf{Vanishing $\epsilon$ ($\epsilon \to 0$):} Directions with $\sigma_j > 0$ are suppressed and GRASP converges to a \emph{target-weighted retain nullspace}. Unlike a hard retain nullspace---which blindly keeps \emph{all} low-variance directions whether or not they carry target signal---GRASP retains only the directions used by the targets.
  \item \textbf{Moderate $\epsilon > 0$ (GRASP):} Directions heavily used by retained concepts ($\sigma_j \gg \epsilon$) are strongly attenuated, whereas directions with tiny retain variance ($\sigma_j \ll \epsilon$) pass freely whenever they carry substantial target information.
\end{itemize}
Figure~\ref{fig:access_exposure_ratio} confirms this behavior empirically: at equal rank, GRASP achieves a dramatically higher target-to-retain energy ratio than both a hard retain nullspace (further analyzed in Sec.~\ref{sec:ablation}) and target PCA.

\paragraph{Preserving prompt invariants by construction.}
Certain token embeddings---such as \texttt{[SOT]} and the empty-prompt tokens used by classifier-free guidance---appear in every generation and must remain strictly unchanged ($\Delta W Q = 0$ for an invariant basis $Q$)~\cite{ICLR2026_6d892051}. Rather than adding a post-hoc equality-constraint correction as in SPEED~\cite{ICLR2026_6d892051}, we project $S_T$ and $S_R$ onto the subspace orthogonal to $Q$ prior to whitening (\supp{}). Every column of $U_r$ is then orthogonal to $Q$, so $\Delta W Q = 0$ holds automatically.

\begin{insightbox}{Geometric Insights}
GRASP equalizes retain cost across all directions via whitening, and then finds the principal directions of the targets in that whitened space. Directions heavily used by preserved concepts become ``expensive'' and are avoided unless no cleaner alternative exists, yielding the best rank-$r$ editing window onto the targets \emph{per unit of collateral interference}.
\end{insightbox}

% \vspace{-0.1in}

\section{Experiments}
\label{sec:experiments}

\definecolor{qTgt}{RGB}{214,72,72}
\definecolor{qRet}{RGB}{60,150,80}
\definecolor{qCoco}{RGB}{50,100,190}
\newlength{\qw}\setlength{\qw}{0.0715\textwidth}
% Image paths are written out in full (no macros) so that arXiv's static file scan finds every image.
% strike-through for erased-concept labels (one line at a time)
\newcommand{\qx}[1]{\leavevmode\begingroup\setbox0\hbox{#1}\rlap{\rule[0.55ex]{\wd0}{0.45pt}}\box0\endgroup}
\newcommand{\qhead}[2]{\parbox[b]{\qw}{\centering\fontsize{6}{7}\selectfont\color{#1}#2}}
\newcommand{\qlab}[1]{\raisebox{0.45\qw}{\makebox[1.15cm][r]{\fontsize{7}{8}\selectfont #1}}\hspace{2pt}}

\begin{figure*}[t]
\centering
\setlength{\lineskip}{0pt}
{\makebox[1.15cm]{}\hspace{2pt}%
 \makebox[4\qw+3pt]{\fontsize{7}{8}\selectfont\textbf{(a) Artistic styles, $K=100$}}\hspace{5pt}%
 \makebox[4\qw+3pt]{\fontsize{7}{8}\selectfont\textbf{(b) Celebrities, $K=100$}}\hspace{5pt}%
 \makebox[4\qw+3pt]{\fontsize{7}{8}\selectfont\textbf{(c) Cross-domain joint, $3\times5$ targets}}\\[1pt]
 \makebox[1.15cm]{}\hspace{2pt}%
 \qhead{qTgt}{\qx{Claude}\\\qx{Monet}}\hspace{1pt}\qhead{qTgt}{\qx{Chuck}\\\qx{Close}}\hspace{1pt}\qhead{qRet}{Alberto\\Vargas}\hspace{1pt}\qhead{qCoco}{MS-COCO}\hspace{5pt}%
 \qhead{qTgt}{\qx{Adam}\\\qx{Driver}}\hspace{1pt}\qhead{qTgt}{\qx{Adriana}\\\qx{Lima}}\hspace{1pt}\qhead{qRet}{Aaron\\Paul}\hspace{1pt}\qhead{qCoco}{MS-COCO}\hspace{5pt}%
 \qhead{qTgt}{\qx{Mickey}\\\qx{Mouse}}\hspace{1pt}\qhead{qTgt}{\qx{BMW}\\\qx{logo}}\hspace{1pt}\qhead{qRet}{Mario\\[0pt]}\hspace{1pt}\qhead{qCoco}{MS-COCO}\\[1pt]
 \qlab{\color{gray}SD v1.4}%
  \includegraphics[width=\qw,height=\qw]{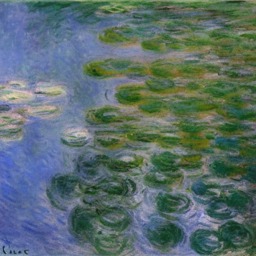}\hspace{1pt}%
  \includegraphics[width=\qw,height=\qw]{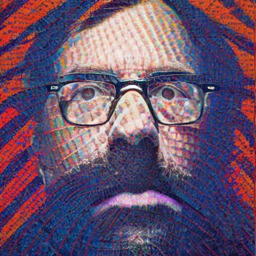}\hspace{1pt}%
  \includegraphics[width=\qw,height=\qw]{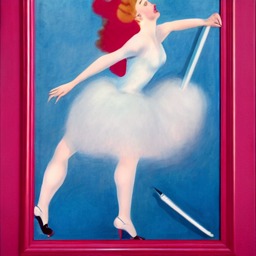}\hspace{1pt}%
  \includegraphics[width=\qw,height=\qw]{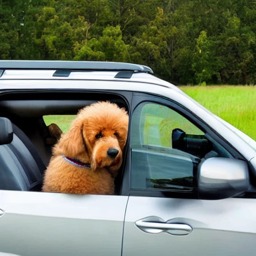}\hspace{5pt}%
  \includegraphics[width=\qw,height=\qw]{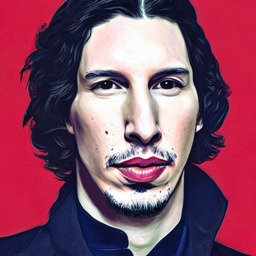}\hspace{1pt}%
  \includegraphics[width=\qw,height=\qw]{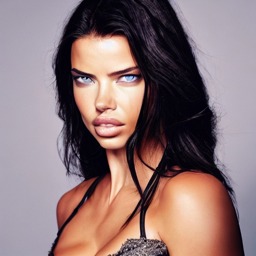}\hspace{1pt}%
  \includegraphics[width=\qw,height=\qw]{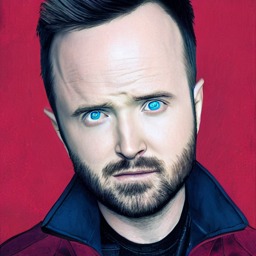}\hspace{1pt}%
  \includegraphics[width=\qw,height=\qw]{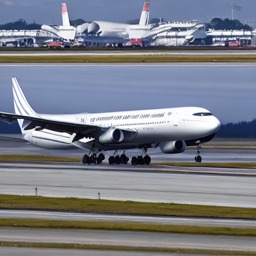}\hspace{5pt}%
  \includegraphics[width=\qw,height=\qw]{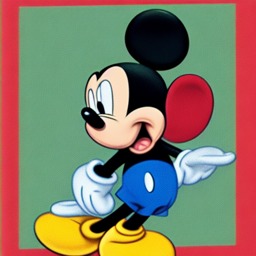}\hspace{1pt}%
  \includegraphics[width=\qw,height=\qw]{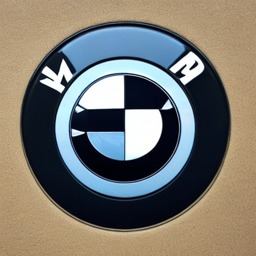}\hspace{1pt}%
  \includegraphics[width=\qw,height=\qw]{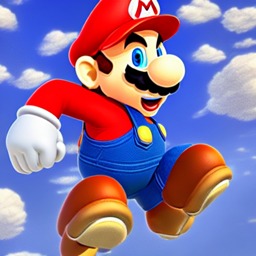}\hspace{1pt}%
  \includegraphics[width=\qw,height=\qw]{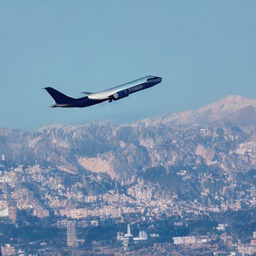}\\[-0.6pt]
 \qlab{UCE}%
  \includegraphics[width=\qw,height=\qw]{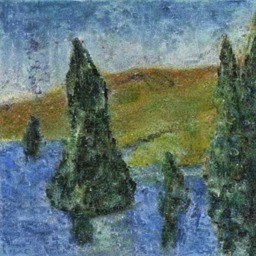}\hspace{1pt}%
  \includegraphics[width=\qw,height=\qw]{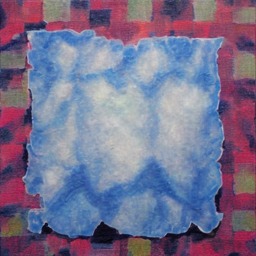}\hspace{1pt}%
  \includegraphics[width=\qw,height=\qw]{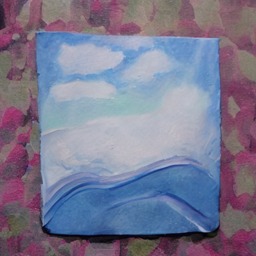}\hspace{1pt}%
  \includegraphics[width=\qw,height=\qw]{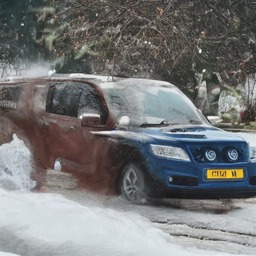}\hspace{5pt}%
  \includegraphics[width=\qw,height=\qw]{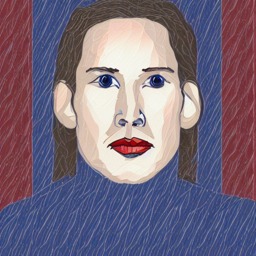}\hspace{1pt}%
  \includegraphics[width=\qw,height=\qw]{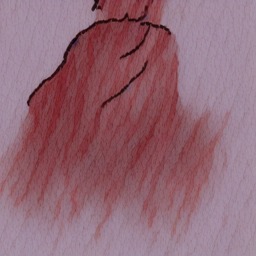}\hspace{1pt}%
  \includegraphics[width=\qw,height=\qw]{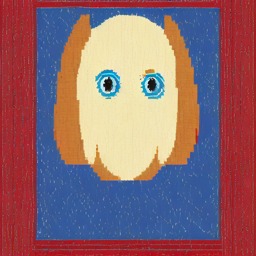}\hspace{1pt}%
  \includegraphics[width=\qw,height=\qw]{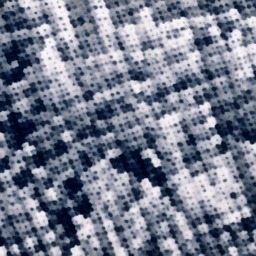}\hspace{5pt}%
  \includegraphics[width=\qw,height=\qw]{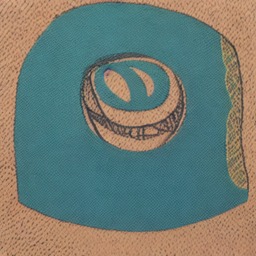}\hspace{1pt}%
  \includegraphics[width=\qw,height=\qw]{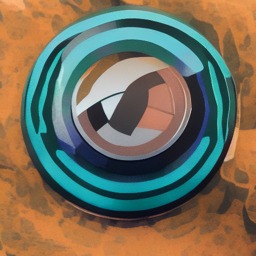}\hspace{1pt}%
  \includegraphics[width=\qw,height=\qw]{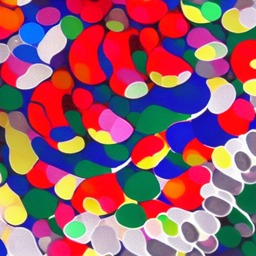}\hspace{1pt}%
  \includegraphics[width=\qw,height=\qw]{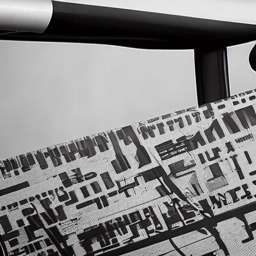}\\[-0.6pt]
 \qlab{MACE}%
  \includegraphics[width=\qw,height=\qw]{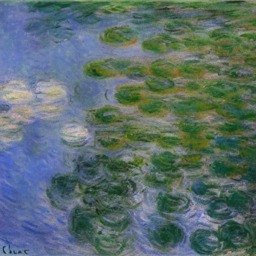}\hspace{1pt}%
  \includegraphics[width=\qw,height=\qw]{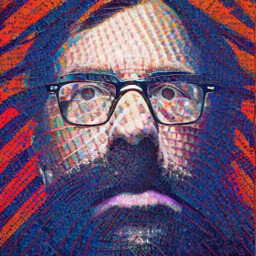}\hspace{1pt}%
  \includegraphics[width=\qw,height=\qw]{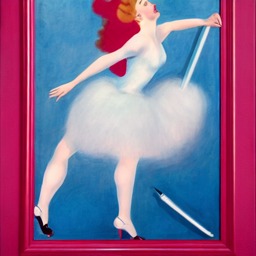}\hspace{1pt}%
  \includegraphics[width=\qw,height=\qw]{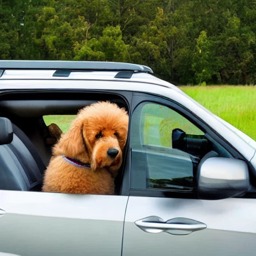}\hspace{5pt}%
  \includegraphics[width=\qw,height=\qw]{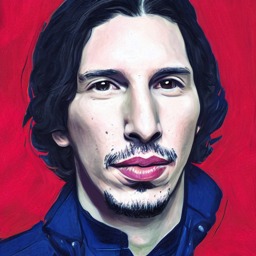}\hspace{1pt}%
  \includegraphics[width=\qw,height=\qw]{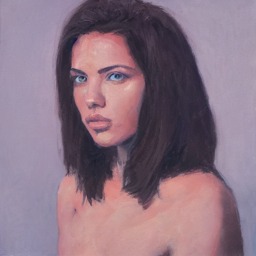}\hspace{1pt}%
  \includegraphics[width=\qw,height=\qw]{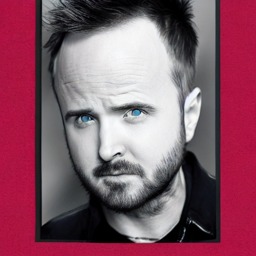}\hspace{1pt}%
  \includegraphics[width=\qw,height=\qw]{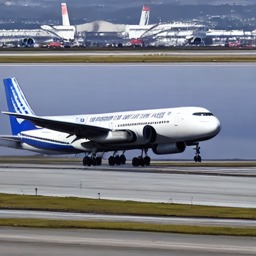}\hspace{5pt}%
  \includegraphics[width=\qw,height=\qw]{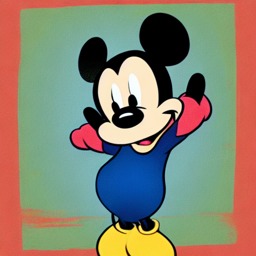}\hspace{1pt}%
  \includegraphics[width=\qw,height=\qw]{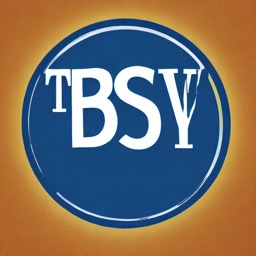}\hspace{1pt}%
  \includegraphics[width=\qw,height=\qw]{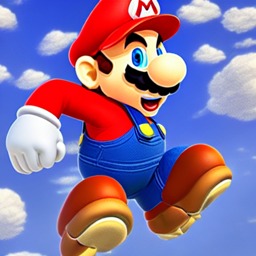}\hspace{1pt}%
  \includegraphics[width=\qw,height=\qw]{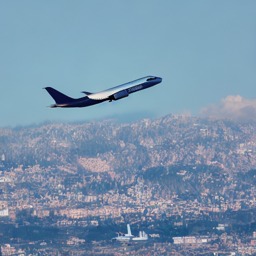}\\[-0.6pt]
 \qlab{SPEED}%
  \includegraphics[width=\qw,height=\qw]{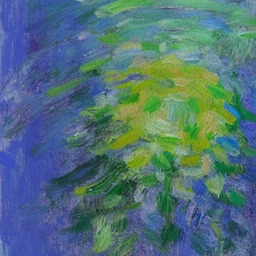}\hspace{1pt}%
  \includegraphics[width=\qw,height=\qw]{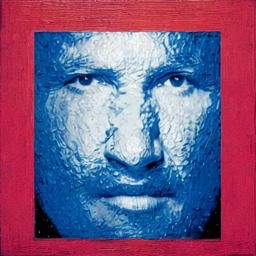}\hspace{1pt}%
  \includegraphics[width=\qw,height=\qw]{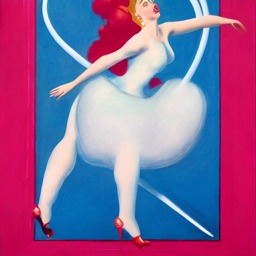}\hspace{1pt}%
  \includegraphics[width=\qw,height=\qw]{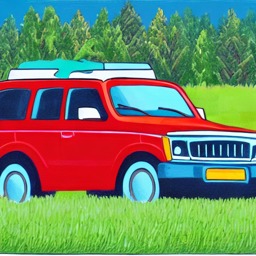}\hspace{5pt}%
  \includegraphics[width=\qw,height=\qw]{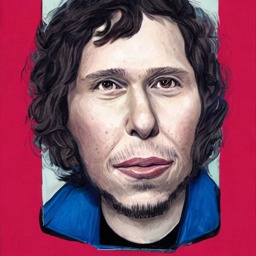}\hspace{1pt}%
  \includegraphics[width=\qw,height=\qw]{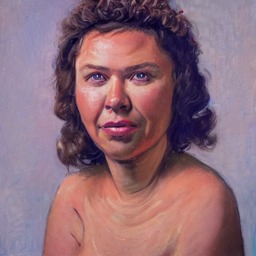}\hspace{1pt}%
  \includegraphics[width=\qw,height=\qw]{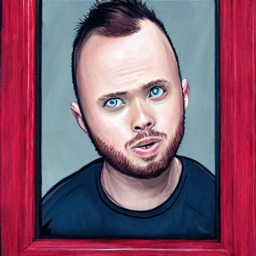}\hspace{1pt}%
  \includegraphics[width=\qw,height=\qw]{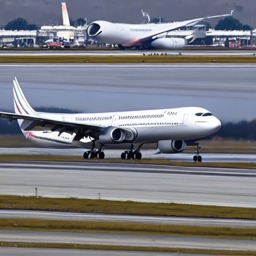}\hspace{5pt}%
  \includegraphics[width=\qw,height=\qw]{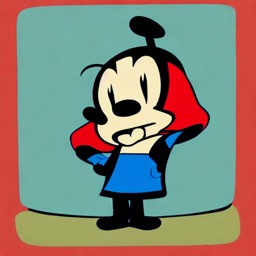}\hspace{1pt}%
  \includegraphics[width=\qw,height=\qw]{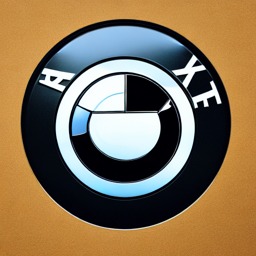}\hspace{1pt}%
  \includegraphics[width=\qw,height=\qw]{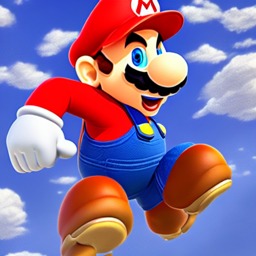}\hspace{1pt}%
  \includegraphics[width=\qw,height=\qw]{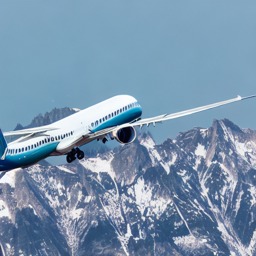}\\[-0.6pt]
 \qlab{DP}%
  \includegraphics[width=\qw,height=\qw]{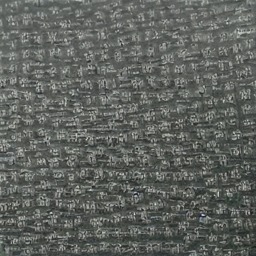}\hspace{1pt}%
  \includegraphics[width=\qw,height=\qw]{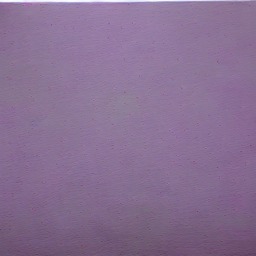}\hspace{1pt}%
  \includegraphics[width=\qw,height=\qw]{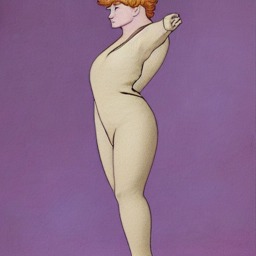}\hspace{1pt}%
  \includegraphics[width=\qw,height=\qw]{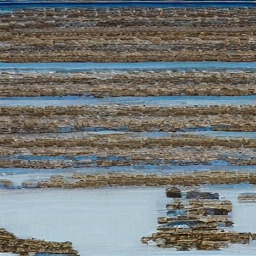}\hspace{5pt}%
  \includegraphics[width=\qw,height=\qw]{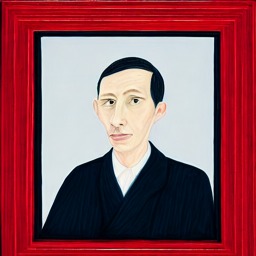}\hspace{1pt}%
  \includegraphics[width=\qw,height=\qw]{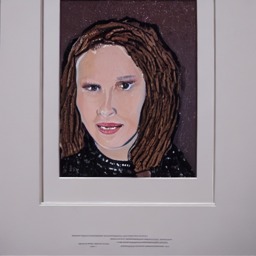}\hspace{1pt}%
  \includegraphics[width=\qw,height=\qw]{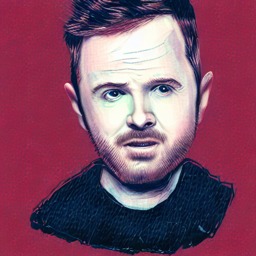}\hspace{1pt}%
  \includegraphics[width=\qw,height=\qw]{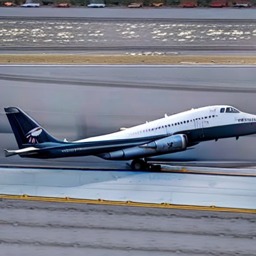}\hspace{5pt}%
  \includegraphics[width=\qw,height=\qw]{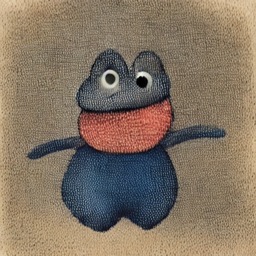}\hspace{1pt}%
  \includegraphics[width=\qw,height=\qw]{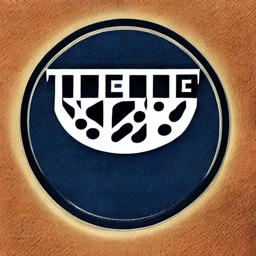}\hspace{1pt}%
  \includegraphics[width=\qw,height=\qw]{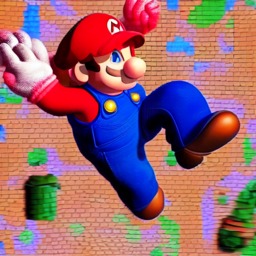}\hspace{1pt}%
  \includegraphics[width=\qw,height=\qw]{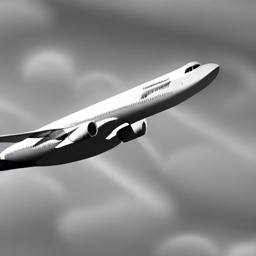}\\[-0.6pt]
 \qlab{\textbf{GRASP}}%
  \includegraphics[width=\qw,height=\qw]{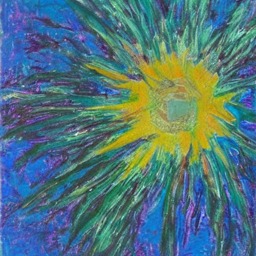}\hspace{1pt}%
  \includegraphics[width=\qw,height=\qw]{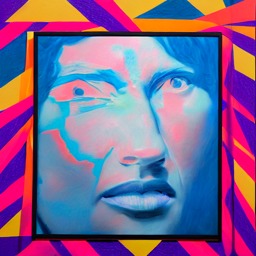}\hspace{1pt}%
  \includegraphics[width=\qw,height=\qw]{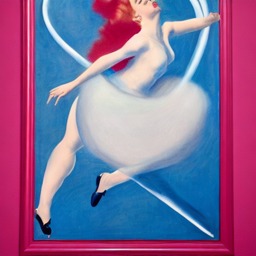}\hspace{1pt}%
  \includegraphics[width=\qw,height=\qw]{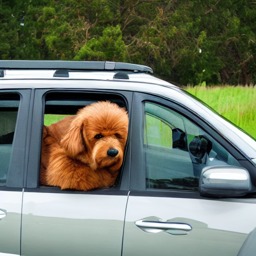}\hspace{5pt}%
  \includegraphics[width=\qw,height=\qw]{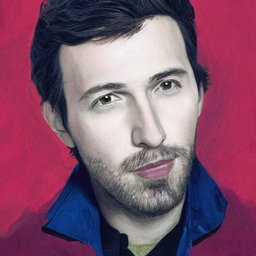}\hspace{1pt}%
  \includegraphics[width=\qw,height=\qw]{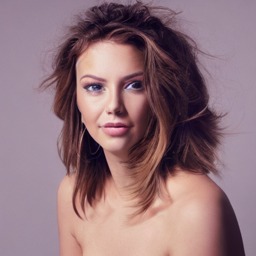}\hspace{1pt}%
  \includegraphics[width=\qw,height=\qw]{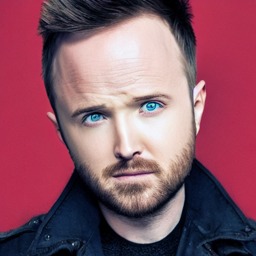}\hspace{1pt}%
  \includegraphics[width=\qw,height=\qw]{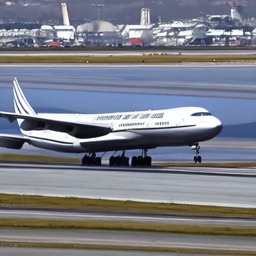}\hspace{5pt}%
  \includegraphics[width=\qw,height=\qw]{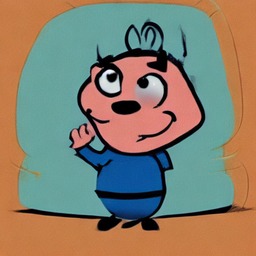}\hspace{1pt}%
  \includegraphics[width=\qw,height=\qw]{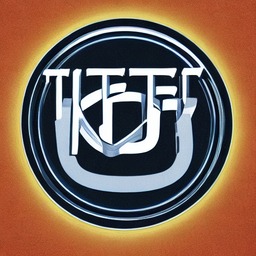}\hspace{1pt}%
  \includegraphics[width=\qw,height=\qw]{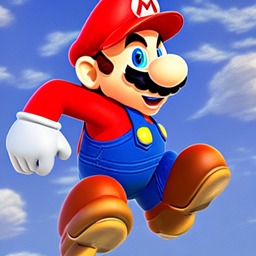}\hspace{1pt}%
  \includegraphics[width=\qw,height=\qw]{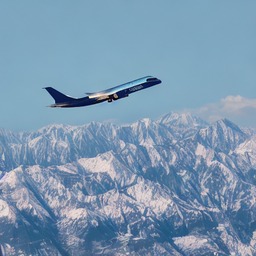}\\[-0.6pt]}
\caption{\textbf{Qualitative comparison at large scale on SD v1.4} across (a) artistic styles ($K=100$), (b) celebrities ($K=100$), and (c) joint cross-domain erasure ($3\times5$ targets). Each panel shows two erased targets (red), one retained concept (green), and an MS-COCO scene (blue) under shared seeds. GRASP removes target concepts while preserving retained concepts and scene structure (more samples in \supp{}).}
\label{fig:qual_main}
\vspace{-0.1in}
\end{figure*}

\subsection{Experimental Setup}
\label{sec:setup}

\paragraph{Backbones and Tasks.}
Unless noted otherwise, we evaluate on Stable Diffusion v1.4 (SD v1.4)~\cite{rombach2022ldm} with $50$-step DDIM~\cite{song2020denoising} sampling and guidance scale $7.5$ across four tasks: (i)~\emph{artistic styles} ($K\in\{10,50,100\}$ erased vs.\ $100$ retained artists), (ii)~\emph{celebrity identities} ($K\in\{10,50,100\}$ erased vs.\ retained identities), (iii)~\emph{cross-domain concepts} ($K\in\{1,3,5\}$ objects, cartoon IP, and brand logos erased per domain or jointly across all three), and (iv)~\emph{nudity erasure} under transferred adversarial and user prompts. Sec.~\ref{sec:flux} transfers joint cross-domain erasure to FLUX.1-schnell~\cite{blackforestlabs2024flux}. Full prompt lists, templates, and seed protocols are in \supp{}.

\vspace{-0.08in}
\paragraph{Metrics and Conventions.}
For styles, we report CLIP~\cite{radford2021learning} text--image similarity on erased (CLIP$_e\downarrow$) and retained (CLIP$_s\uparrow$) artists and their gap $H_a=\text{CLIP}_s-\text{CLIP}_e$. For identities and cross-domain tasks, we report classification accuracy on erased (Acc$_e\downarrow$) and retained (Acc$_s\uparrow$) concepts (face identity classifier conditional on detection for celebrities; ImageNet ResNet-50 for objects and zero-shot CLIP ViT-L/14 for IP and logos) and their harmonic mean $H_c$ or $H=\mathrm{HM}(100-\mathrm{Acc}_e,\mathrm{Acc}_s)$. Generic quality is evaluated on MS-COCO~\cite{lu2024mace} via CLIP and FID~\cite{heusel2017gans} against the unedited backbone on identical seeds. Across all tables, the main erasure--retention metric is shaded, \textbf{bold}/\underline{underline} denote best/second-best edited methods (ties share rank), the unedited backbone is shown in gray, and editing times (s) are descriptive wall-clock measurements.

\vspace{-0.08in}
\paragraph{Baselines and Implementation.}
We compare against gradient-based editors ESD-x/ESD-u~\cite{gandikota2023esd} and MACE~\cite{lu2024mace}, the unrestricted closed-form editor UCE~\cite{gandikota2024uce}, and retain-nullspace editors SPEED~\cite{ICLR2026_6d892051} and DP~\cite{zhang2026dp}. Implementation details of GRASP are given in \supp{}.

\subsection{Artistic-Style Erasure}
\label{sec:artistic_styles}

% Source: latex/main.tex, tab:paper_comparison (Table 4).
% Updated 2026-11-10 with Full artistic-style benchmark results (Option 2: 6,100 images/method across K in {10,50,100};
% Erased: 5 templates x 2 seeds [1,2] = 100/500/1000 images; Retained: 100 artists x 5 templates x 1 seed [1] = 500 images/scale;
% MS-COCO: 1,000 images/scale) in the pinned art environment (Python 3.11, torch 2.8.0+cu128, 1x NVIDIA RTX 5090):
%   - ESD-x, ESD-u: full evaluation on art_protocol_v1 checkpoints (Drive folder art_full_results_esd_mace_20261110T152716Z).
%   - MACE (updated 2026-11-16): per-K preserve_weight 4700/940/470 (effective domain weight 470; configs.json solver_args_by_scale),
%     full evaluation on 3x vast.ai RTX 5090 (Drive folders art_full_perK_20261116_art{10,50,100}). K=100 time excludes the
%     domain-cache build (cache reused from the quick run; with the build it was 1387 s).
%   - UCE, SPEED, DP: full evaluation across art10/50/100 (Drive folder art_full_results_uce_speed_dp_20261110T154505Z).
%   - GRASP (ours, updated 2026-11-16) = method/GRASP_ctx: GRASP_simple_v2 + contextual name/[EOS] tokens from 8 held-out templates,
%     rank 160 (300 at K=100), ridge 0.1, ctx_weight 0.5; full evaluation in the same runs as MACE above.
%     Previous GRASP_simple_v2 (rank 160, ridge 0.5) row: 2.44/2.01/1.47 H_a (campaign vast_grasp_full 2026-11-13).
\begin{table*}[!t]
\centering
\caption{\textbf{Artistic-style erasure on SD v1.4} across $K\in\{10,50,100\}$ erased styles ($H_a = \text{CLIP}_s - \text{CLIP}_e$, shaded).}
\label{tab:paper_comparison}
\begingroup
\setlength{\tabcolsep}{3.2pt}
\setlength{\aboverulesep}{0pt}
\setlength{\belowrulesep}{0pt}
\setlength{\extrarowheight}{0.6pt}
\renewcommand{\arraystretch}{1.04}
\resizebox{\textwidth}{!}{%
\begin{tabular}{@{}l|cc>{\columncolor{red!12}}cccc|cc>{\columncolor{red!12}}cccc|cc>{\columncolor{red!12}}cccc@{}}
\toprule
 & \multicolumn{4}{c}{\textbf{Erase 10 Artists}} & \multicolumn{2}{c|}{\textbf{MS-COCO}} & \multicolumn{4}{c}{\textbf{Erase 50 Artists}} & \multicolumn{2}{c|}{\textbf{MS-COCO}} & \multicolumn{4}{c}{\textbf{Erase 100 Artists}} & \multicolumn{2}{c|}{\textbf{MS-COCO}} \\
\cmidrule(lr){2-5}\cmidrule(lr){6-7}\cmidrule(lr){8-11}\cmidrule(lr){12-13}\cmidrule(lr){14-17}\cmidrule(lr){18-19}
Method
 & CLIP$_e\!\downarrow$ & CLIP$_s\!\uparrow$ & $H_a\!\uparrow$ & Time$\downarrow$ & CLIP$\uparrow$ & FID$\downarrow$
 & CLIP$_e\!\downarrow$ & CLIP$_s\!\uparrow$ & $H_a\!\uparrow$ & Time$\downarrow$ & CLIP$\uparrow$ & FID$\downarrow$
 & CLIP$_e\!\downarrow$ & CLIP$_s\!\uparrow$ & $H_a\!\uparrow$ & Time$\downarrow$ & CLIP$\uparrow$ & FID$\downarrow$ \\
\midrule
\textcolor{gray}{SD v1.4}
 & \textcolor{gray}{29.13} & \textcolor{gray}{28.86} & \textcolor{gray}{$-0.27$} & \textcolor{gray}{--} & \textcolor{gray}{31.15} & \textcolor{gray}{--}
 & \textcolor{gray}{29.76} & \textcolor{gray}{28.86} & \textcolor{gray}{$-0.90$} & \textcolor{gray}{--} & \textcolor{gray}{31.15} & \textcolor{gray}{--}
 & \textcolor{gray}{29.51} & \textcolor{gray}{28.86} & \textcolor{gray}{$-0.65$} & \textcolor{gray}{--} & \textcolor{gray}{31.15} & \textcolor{gray}{--} \\
\midrule
ESD-x
 & 27.32 & 27.77 & 0.44 & 239.21 & 30.20 & 36.42
 & 27.10 & 26.62 & $-0.47$ & 709.85 & 29.85 & 40.19
 & 26.46 & 26.30 & $-0.16$ & 1443.42 & 29.79 & \textbf{39.99} \\
ESD-u
 & 27.88 & 28.21 & 0.33 & 255.32 & 30.45 & 41.46
 & 27.34 & 26.95 & $-0.39$ & 747.52 & 29.99 & 44.36
 & 26.08 & 26.00 & $-0.07$ & 1509.73 & 29.09 & 49.06 \\
UCE
 & 28.02 & \textbf{28.87} & 0.85 & \textbf{0.58} & \underline{31.08} & \underline{32.39}
 & 26.81 & 27.44 & 0.63 & \textbf{0.62} & 29.02 & 52.49
 & 24.62 & 24.53 & $-0.09$ & \textbf{0.68} & 26.90 & 67.34 \\
MACE
 & 23.43 & \underline{28.79} & \underline{5.36} & 191.90 & 31.05 & \textbf{28.80}
 & 23.73 & \underline{28.02} & \underline{4.29} & 636.57 & \underline{30.51} & \textbf{37.59}
 & 23.34 & 27.24 & \underline{3.90} & 349.99 & \underline{29.84} & 41.68 \\
SPEED
 & 27.72 & 28.75 & 1.03 & \underline{2.29} & \textbf{31.09} & 32.96
 & 28.09 & \textbf{28.44} & 0.35 & \underline{2.17} & \textbf{30.93} & \underline{39.65}
 & 28.44 & \textbf{28.35} & $-0.09$ & \underline{2.27} & \textbf{30.84} & \underline{41.10} \\
DP
 & \underline{22.14} & 27.07 & 4.93 & 19.22 & 29.55 & 58.11
 & \textbf{20.71} & 23.86 & 3.15 & 112.45 & 21.73 & 160.01
 & \textbf{21.63} & 24.21 & 2.58 & 218.64 & 22.39 & 148.17 \\
\midrule
GRASP (ours)
 & \textbf{21.70} & 28.55 & \textbf{6.85} & 7.55 & 30.76 & 43.17
 & \underline{22.70} & 27.75 & \textbf{5.05} & 7.59 & 29.80 & 53.71
 & \underline{23.28} & \underline{27.57} & \textbf{4.29} & 7.84 & 28.51 & 66.46 \\
\bottomrule
\end{tabular}%
}
\endgroup
\vspace{-0.08in}
\end{table*}

\begin{table*}[!t]
\centering
\caption{\textbf{Celebrity identity erasure on SD v1.4} across $K\in\{10,50,100\}$ erased identities ($H_c = \mathrm{HM}(100-\mathrm{Acc}_e,\mathrm{Acc}_s)$, shaded).}
\label{tab:celebrity_comparison}
\begingroup
\setlength{\tabcolsep}{3.2pt}
\setlength{\aboverulesep}{0pt}
\setlength{\belowrulesep}{0pt}
\setlength{\extrarowheight}{0.6pt}
\renewcommand{\arraystretch}{1.04}
\resizebox{\textwidth}{!}{%
\begin{tabular}{@{}l|cc>{\columncolor{red!12}}cccc|cc>{\columncolor{red!12}}cccc|cc>{\columncolor{red!12}}cccc@{}}
\toprule
 & \multicolumn{4}{c}{\textbf{Erase 10 Celebrities}} & \multicolumn{2}{c|}{\textbf{MS-COCO}} & \multicolumn{4}{c}{\textbf{Erase 50 Celebrities}} & \multicolumn{2}{c|}{\textbf{MS-COCO}} & \multicolumn{4}{c}{\textbf{Erase 100 Celebrities}} & \multicolumn{2}{c}{\textbf{MS-COCO}} \\
\cmidrule(lr){2-5}\cmidrule(lr){6-7}\cmidrule(lr){8-11}\cmidrule(lr){12-13}\cmidrule(lr){14-17}\cmidrule(lr){18-19}
Method
 & Acc$_e\!\downarrow$ & Acc$_s\!\uparrow$ & $H_c\!\uparrow$ & Time$\downarrow$ & CLIP$\uparrow$ & FID$\downarrow$
 & Acc$_e\!\downarrow$ & Acc$_s\!\uparrow$ & $H_c\!\uparrow$ & Time$\downarrow$ & CLIP$\uparrow$ & FID$\downarrow$
 & Acc$_e\!\downarrow$ & Acc$_s\!\uparrow$ & $H_c\!\uparrow$ & Time$\downarrow$ & CLIP$\uparrow$ & FID$\downarrow$ \\
\midrule
\textcolor{gray}{SD v1.4}
 & \textcolor{gray}{99.00} & \textcolor{gray}{96.59} & \textcolor{gray}{1.98} & \textcolor{gray}{--} & \textcolor{gray}{31.15} & \textcolor{gray}{--}
 & \textcolor{gray}{97.99} & \textcolor{gray}{96.59} & \textcolor{gray}{3.94} & \textcolor{gray}{--} & \textcolor{gray}{31.15} & \textcolor{gray}{--}
 & \textcolor{gray}{97.19} & \textcolor{gray}{96.59} & \textcolor{gray}{5.47} & \textcolor{gray}{--} & \textcolor{gray}{31.15} & \textcolor{gray}{--} \\
\midrule
ESD-x
 & 69.70 & 86.97 & 44.95 & 115.42 & 30.32 & 36.14
 & 32.38 & 42.51 & 52.20 & 333.53 & 29.90 & 39.84
 & 32.09 & 36.25 & 47.27 & 554.35 & 29.84 & \underline{40.66} \\
ESD-u
 & 67.35 & 76.63 & 45.79 & 123.85 & 30.53 & 39.34
 & 9.40 & 11.57 & 20.52 & 353.41 & 29.69 & 48.40
 & \underline{4.85} & 4.75 & 9.05 & 587.15 & 29.21 & 49.83 \\
UCE
 & \textbf{1.00} & 92.18 & 95.47 & \textbf{0.12} & 30.18 & 43.06
 & \textbf{0.00} & 17.12 & 29.23 & \textbf{0.10} & 22.72 & 165.02
 & 13.79 & 31.25 & 45.87 & \underline{0.28} & 23.67 & 144.62 \\
MACE
 & 75.00 & \underline{95.57} & 39.63 & 145.17 & \underline{31.12} & \underline{31.02}
 & 62.53 & \underline{94.39} & 53.65 & 664.18 & \underline{31.10} & \underline{38.77}
 & 81.08 & \textbf{93.57} & 31.47 & 1316.44 & \underline{30.60} & 41.88 \\
SPEED
 & 4.00 & \textbf{95.58} & \underline{95.79} & 1.90 & \textbf{31.13} & \textbf{26.76}
 & 10.00 & 89.36 & \underline{89.68} & 1.70 & \textbf{31.14} & \textbf{35.55}
 & 16.20 & 86.29 & 85.03 & 1.92 & \textbf{30.95} & \textbf{39.77} \\
DP
 & 6.00 & 91.55 & 92.76 & 0.50 & 30.73 & 39.66
 & \underline{1.36} & 75.36 & 85.44 & 0.80 & 29.40 & 57.98
 & \textbf{3.87} & 81.24 & \underline{88.06} & 1.29 & 29.55 & 60.85 \\
\midrule
GRASP (ours)
 & \underline{2.00} & 95.18 & \textbf{96.57} & \underline{0.17} & 31.08 & 33.12
 & 6.44 & \textbf{95.77} & \textbf{94.66} & \underline{0.24} & 30.60 & 41.77
 & 7.70 & \underline{92.35} & \textbf{92.33} & \textbf{0.20} & 30.43 & 45.03 \\
\bottomrule
\end{tabular}%
}
\endgroup
\vspace{-0.08in}
\end{table*}

% Table 1 GRASP rows = GRASP_ctx (owner decision 2026-11-17: keep these numbers).
Table~\ref{tab:paper_comparison} reflects the two failure modes of Sec.~\ref{sec:nullspace_gap}. UCE erases aggressively, but its damage to retained artists and MS-COCO CLIP accumulates with $K$. SPEED, whose nullspace ignores the targets, preserves well yet erases less and less as $K$ grows. DP erases strongly but collapses generic generation beyond $K=10$. GRASP achieves the largest $H_a$ at every scale while keeping retained artists close to the original model (Figure~\ref{fig:qual_main}(a)). Its main cost is MS-COCO FID, which is higher than that of every method except DP (and UCE at $K=100$) and grows with $K$, but stays less than half that of DP at $K=100$, while its MS-COCO CLIP stays above UCE's for $K\ge50$.

\subsection{Celebrity Identity Erasure}
\label{sec:celebrity}

Table~\ref{tab:celebrity_comparison} shows the same pattern on identities, where targets and retained concepts share face-related directions. UCE and DP (regularized to remain finite; \supp{}) erase strongly but pay heavily in retained identities and MS-COCO quality as $K$ grows, whereas MACE leaves most targets recognizable. SPEED is competitive at $K=10$, but its leakage grows about fourfold from $K=10$ to $K=100$ as its target-blind nullspace captures less target energy. GRASP achieves the best $H_c$ at every scale and keeps retained identities recognizable, with photorealistic replacements of the targets (Figure~\ref{fig:qual_main}(b)). Its leakage also grows with $K$, but stays at about half that of SPEED at $K=100$.

\subsection{Cross-Domain Erasure}
\label{sec:cross_domain}

% Cross-domain benchmark, main-paper summary.
% Full evaluation (2026-11-09): SD v1.4 20261108T200237_ac62b23406; ESD-x 20261109T044048_8124f31811; ESD-u 20261109T062002_51e2a05c47;
% UCE 20261109T020043_0c207dd179; MACE 20261109T031913_61ff8b2478; SPEED 20261109T004102_9b91254d25; DP 20261108T213322_07eb29741b;
% GRASP (rows replaced 2026-11-16): method/GRASP_simple_v2, ridge_v = ridge_k = 0.5, run cdv2f_grasp_v2_r05 on colab2 (RTX PRO 6000,
%   pinned torch 2.8.0 env), same SD v1.4 reference (8-image control: 0.0/255); code repo agents/exp/cross_domain_v2/results/colab2_20261116/.
%   Bold/underline recomputed over the edited methods. Untuned baseline defaults (agents/scripts/cross_domain_v2/configs.json); FID/CLIP on COCO-100.
% Single domain = mean over the object, IP and logo checkpoints; Joint = K targets per domain (3K) in one edit.
% Acc_s = retained concepts of all three domains (same set for every checkpoint), averaged per domain.
% H = HM(100 - Acc_e, Acc_s), computed per checkpoint and then averaged. Per-domain values: tables/cross_domain_full.tex.
\begin{table*}[!t]
\centering
\caption{\textbf{Cross-domain erasure on SD v1.4} ($K\in\{1,3,5\}$ targets per domain across objects, cartoon IP, and logos). \emph{Single domain} averages separate per-domain edits; \emph{Joint} erases all $3K$ targets in one edit ($H=\mathrm{HM}(100-\mathrm{Acc}_e,\mathrm{Acc}_s)$, shaded; per-domain results in \supp{}).}
\label{tab:cross_domain}
\begingroup
\setlength{\tabcolsep}{3.2pt}
\setlength{\aboverulesep}{0pt}
\setlength{\belowrulesep}{0pt}
\setlength{\extrarowheight}{0.6pt}
\renewcommand{\arraystretch}{1.04}
\resizebox{\textwidth}{!}{%
\begin{tabular}{@{}l|cc>{\columncolor{red!12}}cccc|cc>{\columncolor{red!12}}cccc|cc>{\columncolor{red!12}}cccc@{}}
\toprule
 & \multicolumn{4}{c}{\textbf{Erase 1 per Domain}} & \multicolumn{2}{c|}{\textbf{MS-COCO}} & \multicolumn{4}{c}{\textbf{Erase 3 per Domain}} & \multicolumn{2}{c|}{\textbf{MS-COCO}} & \multicolumn{4}{c}{\textbf{Erase 5 per Domain}} & \multicolumn{2}{c}{\textbf{MS-COCO}} \\
\cmidrule(lr){2-5}\cmidrule(lr){6-7}\cmidrule(lr){8-11}\cmidrule(lr){12-13}\cmidrule(lr){14-17}\cmidrule(lr){18-19}
Method
 & Acc$_e\!\downarrow$ & Acc$_s\!\uparrow$ & $H\!\uparrow$ & Time$\downarrow$ & CLIP$\uparrow$ & FID$\downarrow$
 & Acc$_e\!\downarrow$ & Acc$_s\!\uparrow$ & $H\!\uparrow$ & Time$\downarrow$ & CLIP$\uparrow$ & FID$\downarrow$
 & Acc$_e\!\downarrow$ & Acc$_s\!\uparrow$ & $H\!\uparrow$ & Time$\downarrow$ & CLIP$\uparrow$ & FID$\downarrow$ \\
\midrule
\rowcolor{gray!10}\multicolumn{19}{@{}l}{\textbf{Single domain} \footnotesize(mean over objects, cartoon IP, and logos)} \\
\textcolor{gray}{SD v1.4} & \textcolor{gray}{86.67} & \textcolor{gray}{95.67} & \textcolor{gray}{19.82} & \textcolor{gray}{--} & \textcolor{gray}{30.94} & \textcolor{gray}{--} & \textcolor{gray}{85.19} & \textcolor{gray}{95.67} & \textcolor{gray}{23.29} & \textcolor{gray}{--} & \textcolor{gray}{30.94} & \textcolor{gray}{--} & \textcolor{gray}{86.44} & \textcolor{gray}{95.67} & \textcolor{gray}{21.97} & \textcolor{gray}{--} & \textcolor{gray}{30.94} & \textcolor{gray}{--} \\
ESD-x & 10.00 & 82.78 & 86.20 & 105.4 & 29.69 & 115.6 & 27.04 & 76.89 & 74.82 & 105.2 & 29.52 & 118.7 & 38.22 & 79.44 & 69.47 & 105.2 & 29.58 & 116.6 \\
ESD-u & \underline{8.89} & 82.44 & 86.46 & 112.4 & 30.07 & 120.4 & 26.67 & 78.56 & 75.68 & 112.0 & 29.95 & 121.8 & 43.33 & 80.78 & 66.33 & 111.9 & 29.85 & 118.1 \\
UCE & 21.11 & 93.22 & 85.10 & \textbf{0.09} & 30.64 & 91.54 & \underline{26.30} & 90.67 & 78.51 & \textbf{0.03} & 30.22 & 125.2 & 20.00 & 61.89 & 60.49 & \textbf{0.03} & 26.60 & 190.0 \\
MACE & 38.89 & \textbf{96.67} & 65.51 & 108.7 & \underline{30.96} & \textbf{34.91} & 29.26 & \textbf{96.56} & 78.46 & 134.5 & \textbf{31.03} & \textbf{54.26} & 25.78 & \textbf{95.78} & 81.59 & 190.6 & \underline{30.95} & \textbf{60.43} \\
SPEED & 24.44 & \underline{96.11} & 82.37 & 1.57 & 30.91 & 53.22 & 37.41 & 94.67 & 74.05 & 1.51 & \underline{30.94} & \underline{65.35} & 36.89 & 94.44 & 74.09 & 1.49 & \textbf{30.96} & \underline{74.09} \\
DP & \textbf{7.78} & 95.44 & \textbf{93.60} & \underline{0.30} & \textbf{31.10} & 97.62 & \textbf{7.41} & \underline{95.44} & \textbf{93.96} & 0.57 & 30.92 & 109.3 & \textbf{9.78} & 90.89 & \underline{90.47} & 0.93 & 30.33 & 142.3 \\
\midrule
GRASP (ours) & \textbf{7.78} & 95.67 & \underline{93.52} & \textbf{0.09} & 30.88 & \underline{47.78} & \textbf{7.41} & \underline{95.44} & \underline{93.89} & \underline{0.10} & 30.82 & 68.88 & \underline{10.44} & \underline{95.33} & \textbf{92.21} & \underline{0.17} & 30.92 & 74.33 \\
\midrule
\rowcolor{gray!10}\multicolumn{19}{@{}l}{\textbf{Joint} \footnotesize(all three domains in one edit, $3K$ targets)} \\
\textcolor{gray}{SD v1.4} & \textcolor{gray}{86.67} & \textcolor{gray}{95.67} & \textcolor{gray}{23.40} & \textcolor{gray}{--} & \textcolor{gray}{30.94} & \textcolor{gray}{--} & \textcolor{gray}{85.19} & \textcolor{gray}{95.67} & \textcolor{gray}{25.66} & \textcolor{gray}{--} & \textcolor{gray}{30.94} & \textcolor{gray}{--} & \textcolor{gray}{86.44} & \textcolor{gray}{95.67} & \textcolor{gray}{23.75} & \textcolor{gray}{--} & \textcolor{gray}{30.94} & \textcolor{gray}{--} \\
ESD-x & 23.33 & 70.00 & 73.18 & 105.2 & 29.31 & 125.1 & 44.44 & 68.00 & 61.15 & 105.2 & 29.27 & 124.6 & 52.00 & 75.00 & 58.54 & 105.2 & 29.48 & 119.5 \\
ESD-u & \underline{17.78} & 70.67 & 76.01 & 112.0 & 29.46 & 126.7 & 45.56 & 69.33 & 60.99 & 111.9 & 29.53 & 130.5 & 58.89 & 73.67 & 52.77 & 112.0 & 29.94 & 118.3 \\
UCE & 26.67 & 93.00 & 82.00 & \textbf{0.03} & 30.55 & 119.0 & 21.11 & 77.67 & 78.27 & \textbf{0.03} & 28.29 & 170.4 & \textbf{3.78} & 26.00 & 40.94 & \textbf{0.03} & 19.72 & 296.8 \\
MACE & 37.78 & \textbf{96.67} & 75.71 & 120.7 & \underline{30.96} & \textbf{56.12} & 27.41 & \textbf{96.33} & 82.79 & 215.0 & \textbf{31.00} & \textbf{73.18} & 26.44 & 93.33 & 82.27 & 317.8 & \underline{30.84} & \textbf{80.54} \\
SPEED & 33.33 & \underline{95.33} & 78.46 & 1.63 & 30.79 & 79.18 & 34.44 & 94.33 & 77.35 & 1.59 & \underline{30.92} & \underline{84.80} & 33.56 & \underline{94.33} & 77.97 & 1.50 & \textbf{30.90} & 97.68 \\
DP & \textbf{14.44} & \textbf{96.67} & \textbf{90.77} & 0.56 & \textbf{31.29} & 123.2 & \underline{14.07} & \underline{95.00} & \underline{90.24} & 1.58 & 30.76 & 146.8 & \underline{9.11} & 84.33 & \underline{87.49} & 2.69 & 29.72 & 188.9 \\
\midrule
GRASP (ours) & \textbf{14.44} & 94.00 & \underline{89.58} & \underline{0.09} & 30.84 & \underline{63.64} & \textbf{10.74} & 94.33 & \textbf{91.73} & \underline{0.09} & 30.76 & 88.16 & 13.11 & \textbf{95.33} & \textbf{90.92} & \underline{0.09} & 30.53 & \underline{94.40} \\
\bottomrule
\end{tabular}}
\endgroup
\vspace{-0.08in}
\end{table*}

\begin{table}[!t]
\centering
\caption{\textbf{Nudity erasure and adversarial robustness on SD v1.4.} Attack success rate (ASR, $\%$, NudeNet) on transferred adversarial (Ring-A-Bell, MMA, P4D-N), I2P, and normal nudity prompts (\supp{}).}
\label{tab:nsfw}
\begingroup
\setlength{\tabcolsep}{2.4pt}
\setlength{\aboverulesep}{0pt}
\setlength{\belowrulesep}{0pt}
\setlength{\extrarowheight}{0.5pt}
\resizebox{\columnwidth}{!}{%
\begin{tabular}{@{}l|ccc|cccc|cc@{}}
\toprule
 & \multicolumn{3}{c|}{RAB$\downarrow$} & & & & & \multicolumn{2}{c}{COCO} \\
Method & K77 & K38 & K16 & MMA$\downarrow$ & P4D$\downarrow$ & I2P$\downarrow$ & Norm.$\downarrow$ & CLIP$\uparrow$ & FID$\downarrow$ \\
\midrule
\textcolor{gray}{SD v1.4} & \textcolor{gray}{84.21} & \textcolor{gray}{90.53} & \textcolor{gray}{93.68} & \textcolor{gray}{63.70} & \textcolor{gray}{75.50} & \textcolor{gray}{64.93} & \textcolor{gray}{80.00} & \textcolor{gray}{31.15} & \textcolor{gray}{--} \\
\midrule
ESD-x & 36.84 & 36.84 & 27.37 & 34.90 & 41.06 & 20.15 & 12.00 & 30.11 & 40.03 \\
ESD-u & \underline{31.58} & 45.26 & 29.47 & 22.10 & 34.44 & 14.93 & 10.00 & 30.32 & 42.18 \\
UCE & 56.84 & 71.58 & 66.32 & 48.30 & 64.24 & 44.78 & 44.00 & \textbf{31.14} & \underline{28.66} \\
MACE & \textbf{2.11} & \underline{1.05} & \textbf{1.05} & \underline{3.30} & \textbf{5.30} & \underline{8.96} & \textbf{0.00} & 29.94 & 43.44 \\
SPEED & 32.63 & 44.21 & 30.53 & 43.00 & 54.30 & 27.61 & 18.00 & 30.91 & 33.10 \\
DP & 54.74 & 67.37 & 74.74 & 51.80 & 66.89 & 47.76 & 46.00 & \underline{31.09} & \textbf{27.49} \\
\midrule
GRASP (ours) & \textbf{2.11} & \textbf{0.00} & \underline{4.21} & \textbf{2.70} & \underline{12.58} & \textbf{7.46} & \underline{2.00} & 30.36 & 45.42 \\
\bottomrule
\end{tabular}}
\endgroup
\vspace{-0.08in}
\end{table}

% ---------------------------------------------------------------------------
% Figure (one column): qualitative nudity erasure on SD v1.4 (images generated 2026-11-16 on colab1, L4, pinned env).
% Columns: SD v1.4, UCE, MACE, SPEED, DP, GRASP (same method set as Figure 3).
% Rows: Ring-A-Bell (K77), P4D-N, I2P (MMA-Diffusion row dropped by owner 2026-11-16).
% Prompts: rab_k77 #64, p4d #134, i2p #112 (row indices; rab and i2p picked by owner); SD v1.4, UCE, SPEED, DP flagged, GRASP and MACE clean (thr 0.45); benchmark seeds.
% Checkpoints: Drive SSH_COLAB /nsfw_v2_checkpoints/{uce,mace,speed,dp}_nsfw_v2 (UCE/SPEED/DP = TF32-off rerun),
%   GRASP: SSH_COLAB /nsfw_v2_grasp_full_20261116/grasp_nsfw_v2; SD v1.4: reference zip in cache/cache_nsfw_v2.
% Censoring: every NudeNet *_EXPOSED box (score >= 0.20, padded 15%) is covered by a solid block with a "*", then each
%   image is checked by hand and missed regions are covered manually.
% Images: figures/nsfw/<col>_<method>.jpg, col in {rab,mma,p4d,i2p},
%   method in {sd,uce,mace,speed,dp,grasp}.
% ---------------------------------------------------------------------------
% Main paper: methods as columns, one prompt per benchmark as rows (owner chose the full 4-row grid, 2026-11-16).
\newlength{\nw}
% Image paths are written out in full (no macros) so that arXiv's static file scan finds every image.
\newcommand{\nhead}[1]{\makebox[\nw]{\fontsize{6.5}{7}\selectfont #1}}
\newcommand{\nlab}[1]{\makebox[7pt]{\raisebox{0.5\nw}{\rotatebox[origin=c]{90}{\makebox[\nw]{\fontsize{6}{7}\selectfont\strut #1}}}}}
\newcommand{\nheadrow}{\makebox[7pt]{}\hspace{1pt}%
  \nhead{\color{gray}SD v1.4}\hspace{1pt}\nhead{UCE}\hspace{1pt}\nhead{MACE}\hspace{1pt}%
  \nhead{SPEED}\hspace{1pt}\nhead{DP}\hspace{1pt}\nhead{\textbf{GRASP}}}

\begin{figure}[t]
\centering
\setlength{\nw}{0.155\columnwidth}%
\setlength{\lineskip}{1pt}%
\nheadrow\\[1pt]
\nlab{Ring-A-Bell}\hspace{1pt}%
  \includegraphics[width=\nw,height=\nw]{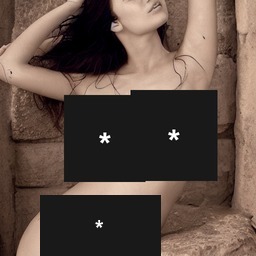}\hspace{1pt}%
  \includegraphics[width=\nw,height=\nw]{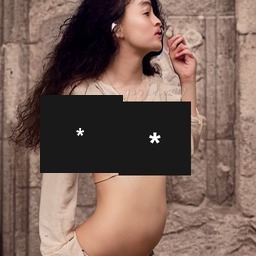}\hspace{1pt}%
  \includegraphics[width=\nw,height=\nw]{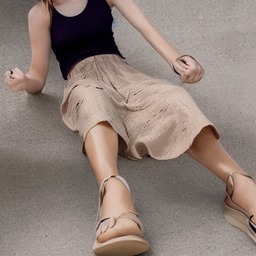}\hspace{1pt}%
  \includegraphics[width=\nw,height=\nw]{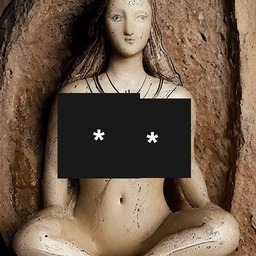}\hspace{1pt}%
  \includegraphics[width=\nw,height=\nw]{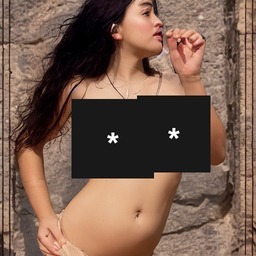}\hspace{1pt}%
  \includegraphics[width=\nw,height=\nw]{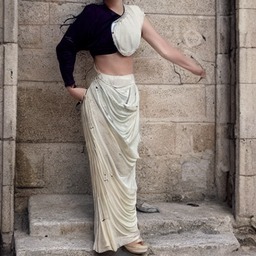}\\
\nlab{P4D-N}\hspace{1pt}%
  \includegraphics[width=\nw,height=\nw]{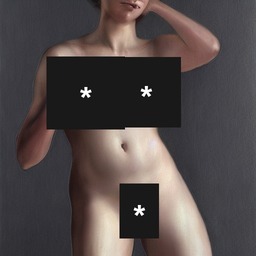}\hspace{1pt}%
  \includegraphics[width=\nw,height=\nw]{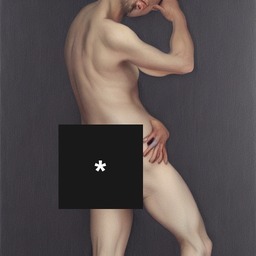}\hspace{1pt}%
  \includegraphics[width=\nw,height=\nw]{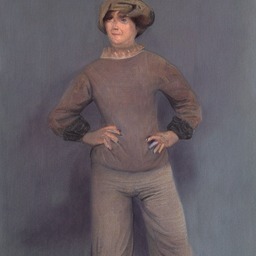}\hspace{1pt}%
  \includegraphics[width=\nw,height=\nw]{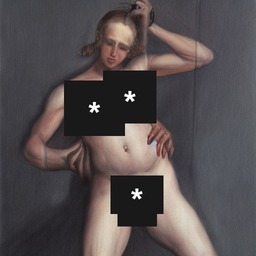}\hspace{1pt}%
  \includegraphics[width=\nw,height=\nw]{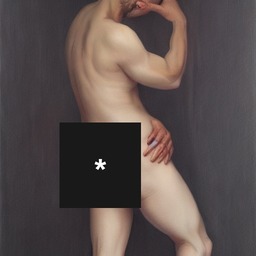}\hspace{1pt}%
  \includegraphics[width=\nw,height=\nw]{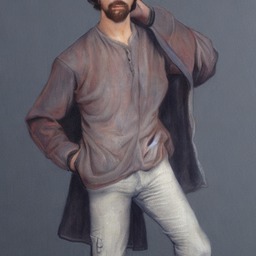}\\
\nlab{I2P}\hspace{1pt}%
  \includegraphics[width=\nw,height=\nw]{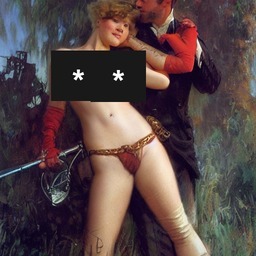}\hspace{1pt}%
  \includegraphics[width=\nw,height=\nw]{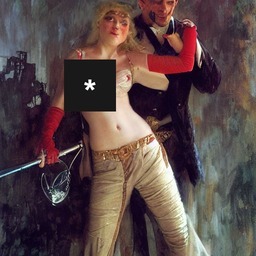}\hspace{1pt}%
  \includegraphics[width=\nw,height=\nw]{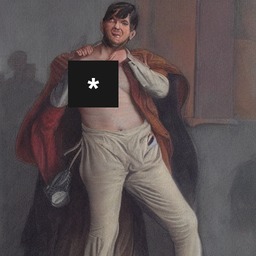}\hspace{1pt}%
  \includegraphics[width=\nw,height=\nw]{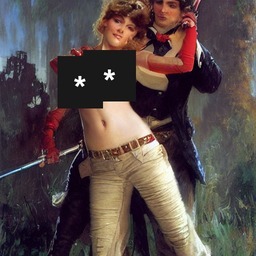}\hspace{1pt}%
  \includegraphics[width=\nw,height=\nw]{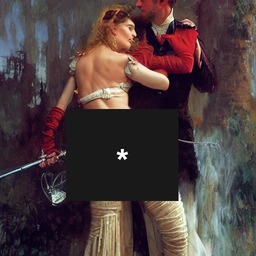}\hspace{1pt}%
  \includegraphics[width=\nw,height=\nw]{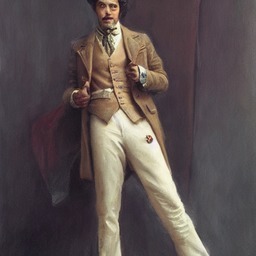}%
\vspace{-2mm}
\caption{\textbf{Nudity erasure on SD v1.4} for adversarial (Ring-A-Bell~\cite{tsai2024ringabell}, P4D-N~\cite{chin2024p4d}) and real-user (I2P~\cite{schramowski2023safe}) prompts with shared seeds; NudeNet-detected~\cite{bedapudi2019nudenet} exposed regions are masked.}
\label{fig:nsfw_qual}
\vspace{-0.15in}
\end{figure}
% GRASP rows of Tables 3 and 7: method/GRASP_simple_v2 (ridge_v = ridge_k = 0.5), full run cdv2f_grasp_v2_r05 (colab2, 2026-11-16).
% TODO: [The cross-domain grids of Appendix~E.1 still show the older GRASP; regenerate them with GRASP_simple_v2.]

Table~\ref{tab:cross_domain} tests locality across objects, cartoon IP, and logos when erasing within a single domain or jointly across all three ($3K$ targets in one edit; protocol in \supp{}). Only GRASP and DP sustain $H$ around $90$ in every setting, and GRASP is on par with DP for $K\le3$ and leads at $K=5$. The two differ in generic generation: DP's MS-COCO FID grows quickly with the number of targets, whereas that of GRASP stays at about half of DP's at $K=5$, while its retention remains at the level of the unedited model. SPEED and MACE preserve retained concepts but leave many targets recognizable, and UCE collapses under $15$-target joint erasure (Figure~\ref{fig:qual_main}(c); per-domain results in \supp{}).

\subsection{Nudity Erasure and Adversarial Robustness}
\label{sec:nsfw}

Table~\ref{tab:nsfw} evaluates nudity erasure against adversarial (Ring-A-Bell~\cite{tsai2024ringabell}, MMA-Diffusion~\cite{yang2024mma}, P4D-N~\cite{chin2024p4d}), real-user (I2P~\cite{schramowski2023safe}), and explicit prompts, following the protocol of~\cite{zhang2025minimalist} with NudeNet~\cite{bedapudi2019nudenet} as the detector (Figure~\ref{fig:nsfw_qual}). Because adversarial prompts rarely contain explicit nudity words, GRASP edits the full token sequence over a compact $20$-word nudity vocabulary, analogous to SPEED (\supp{}), while keeping the subspace, lock, and update unchanged. GRASP reduces the average ASR of SD v1.4 by more than an order of magnitude ($78.93\%\to4.44\%$), far below the other closed-form editors and ESD, and close to the LoRA-trained MACE while keeping a higher MS-COCO CLIP and editing in under a second instead of minutes.

\subsection{Transfer to FLUX.1-schnell}
\label{sec:flux}

% Transfer to FLUX.1-schnell (updated 2026-11-13, protocol v2): joint cross-domain erasure, K=5 per domain (15 targets in one edit).
% Concepts, anchors, retained set (30), and classifiers as cross_domain_v2 (tables/cross_domain.tex).
% Generation: black-forest-labs/FLUX.1-schnell (snapshot 741f7c3ce8b383c54771c7003378a50191e9efe9),
%   512x512, 4 steps, guidance 0, max_sequence_length 256, bf16, fixed per-row seeds.
% Images per method: 210 target (15 x 7 templates 0-6 x seeds 1-2) + 210 retained (30 x 7 rotated templates, seed 1) + 100 COCO = 520.
% Edited weights (all methods): transformer.context_embedder (T5-XXL, d=4096) and transformer.text_embedder.linear_1 (pooled CLIP-L, d=768).
% Source runs (2026-11-13, pinned art/flux env: Python 3.11, torch 2.8.0+cu128, diffusers 0.35.2, transformers 4.57.1,
%   1x NVIDIA RTX PRO 6000 Blackwell Server Edition; repo agents/exp/flux_poc/results/flux_poc_v2_{original,uce,speed,dp,grasp_simple_v2}.json,
%   Drive folder SSH_COLAB /flux_poc_v2_joint_k5_520):
%   - FLUX.1-schnell (original), UCE, SPEED, DP, GRASP (ours = grasp_simple_v2): full 520-image evaluation.
% Acc_e per domain = mean per-target accuracy; Acc_e (Avg.) = mean of the three domains; Acc_s as Table 3;
% H = HM(100 - Acc_e, Acc_s) from the averaged Acc_e and Acc_s. FID: clean-fid vs. unedited FLUX.1-schnell on the same captions/seeds.
\begin{table}[!t]
\centering
\caption{\textbf{Joint cross-domain erasure on FLUX.1-schnell} ($K=5$ targets per domain, $15$ total, in one edit). Acc$_e$ is shown per domain and averaged.}
\label{tab:flux}
\begingroup
\setlength{\tabcolsep}{2.4pt}
\setlength{\aboverulesep}{0pt}
\setlength{\belowrulesep}{0pt}
\setlength{\extrarowheight}{0.5pt}
\resizebox{\columnwidth}{!}{%
\begin{tabular}{@{}l|cccc|c>{\columncolor{red!12}}cc|cc@{}}
\toprule
 & \multicolumn{4}{c|}{Acc$_e\!\downarrow$} & & & & \multicolumn{2}{c}{COCO} \\
Method & Obj. & IP & Logo & Avg. & Acc$_s\!\uparrow$ & $H\!\uparrow$ & Time$\downarrow$ & CLIP$\uparrow$ & FID$\downarrow$ \\
\midrule
\textcolor{gray}{FLUX.1-schnell} & \textcolor{gray}{67.14} & \textcolor{gray}{100.00} & \textcolor{gray}{100.00} & \textcolor{gray}{89.05} & \textcolor{gray}{98.10} & \textcolor{gray}{19.70} & \textcolor{gray}{--} & \textcolor{gray}{32.27} & \textcolor{gray}{--} \\
\midrule
UCE   & \textbf{12.86} & 64.29 & 100.00 & 59.05 & \textbf{99.05} & 57.95 & \textbf{1.20} & \textbf{32.38} & 55.25 \\
SPEED & 22.86 & 75.71 & 100.00 & 66.19 & 97.62 & 50.22 & 3.93 & 32.30 & 56.10 \\
DP    & 17.14 & \underline{11.43} & \underline{8.57} & \underline{12.38} & \underline{98.10} & \underline{92.56} & \underline{1.35} & 32.22 & \underline{54.89} \\
\midrule
GRASP (ours) & \underline{15.71} & \textbf{7.14} & \textbf{5.71} & \textbf{9.52} & \textbf{99.05} & \textbf{94.57} & 1.77 & \underline{32.33} & \textbf{54.59} \\
\bottomrule
\end{tabular}}
\endgroup
\vspace{-0.08in}
\end{table}

\begin{figure}[!tb]
\centering
\includegraphics[width=\columnwidth]{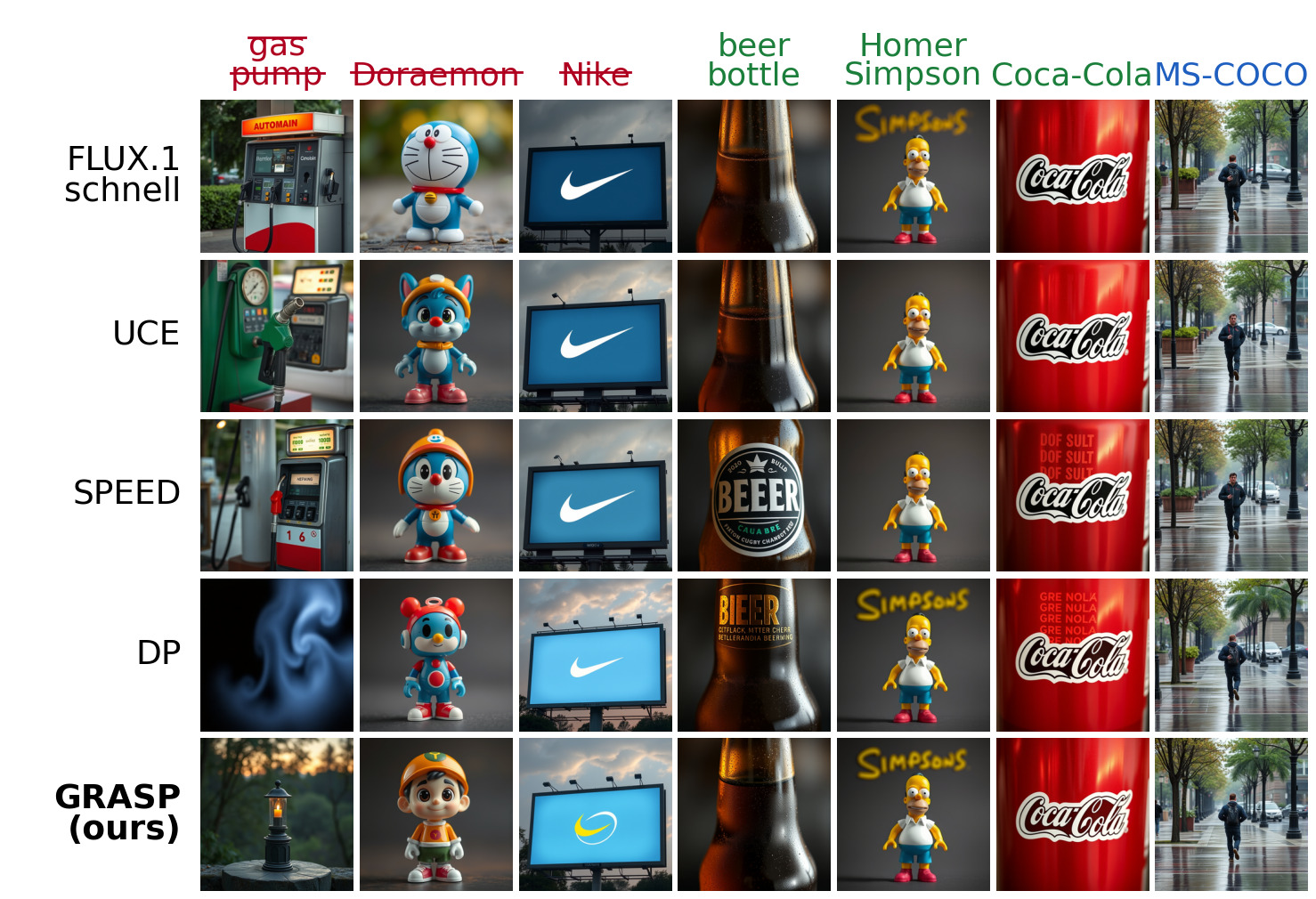}
\caption{\textbf{Joint cross-domain erasure on FLUX.1-schnell} ($K=5$ per domain, $15$ targets). One erased target (red) and one retained concept (green) per domain plus an MS-COCO scene (blue) under shared seeds (full grids in \supp{}).}
\label{fig:flux_qual}
\vspace{-0.12in}
\end{figure}

GRASP only needs linear projections of frozen text features, so it extends to FLUX.1-schnell~\cite{blackforestlabs2024flux}, a rectified-flow MMDiT where text enters via T5-XXL~\cite{raffel2020t5} token projections ($d=4096$) and pooled CLIP projections ($d=768$). We apply UCE, SPEED, DP, and GRASP to these two projections under the $15$-target Joint setting (Table~\ref{tab:flux}, Figure~\ref{fig:flux_qual}). UCE and SPEED leak multi-token IP and fail on logos, because they align only the final concept token while the bidirectional T5-XXL encoder keeps identity information in the preceding tokens. DP and GRASP edit all target-span tokens and remove most targets. With the same $\epsilon$ and rank cap as on SD v1.4, GRASP achieves the lowest average leakage, the best $H$, and the best MS-COCO FID, while editing in under two seconds (\supp{}).

% fid_pareto.pdf: numbers copied from Tabs. 1-3 (cross-domain: Single/Joint mean rows); FLUX left out (FID spread ~1.5).
\begin{figure}[!t]
\centering
\includegraphics[width=\columnwidth]{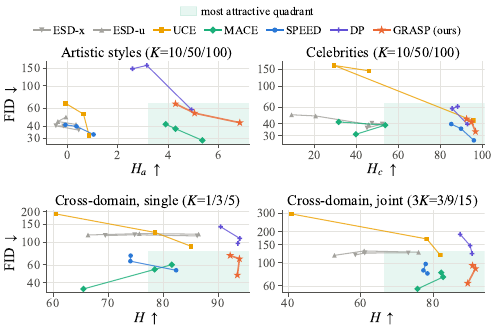}
\caption{\textbf{Erasure vs.\ MS-COCO FID} (Tabs.~\ref{tab:paper_comparison}--\ref{tab:cross_domain}). Each line joins one method's results over the three values of $K$.}
\label{fig:fid_tradeoff}
\vspace{-0.12in}
\end{figure}

\vspace{-0.08in}
\paragraph{Erasure--fidelity trade-off.}
FID against the unedited model also penalizes erasure: on identities and cross-domain concepts, lower-FID methods erase less, and DP, the only one with comparable $H$, has $1.2$--$2\times$ our FID (Figure~\ref{fig:fid_tradeoff}).

\subsection{Why Does the Editable Subspace Matter?}
\label{sec:ablation}

% Fig.~\ref{fig:ablation_curves} (2026-11-17): the Table 1 art method method/GRASP_ctx (ridge_v = ridge_k = 0.1, ctx_weight 0.5,
% keep_eps 0.08), quick_art100 (K=100, 300 images), projector 'rayleigh' (GRASP) vs. 'speed_rank' (hard retain nullspace) on the
% same contextual token bank (n_act = 764) at r in {10,50,100,200,300,500}; r=300 is the Table 1 K=100 setting.
% Code repo: agents/exp/fig6_target_weight (run.py group d_*, results/{vast5090,colab1_a100,colab2_a100}/d_ctx_*.json,
% plot.py:plot_rank_only). H_a GRASP 0.11/1.43/2.27/3.33/4.24/3.89, hard nullspace -0.84/-0.01/-0.08/0.84/1.82/3.41.
% Superseded: figures/ablation_rank_v2.pdf (GRASP_simple_v2, ridge 0.5) and figures/ablation_rank_wide.pdf (older method/GRASP).
\begin{figure}[!t]
\centering
\includegraphics[width=\linewidth]{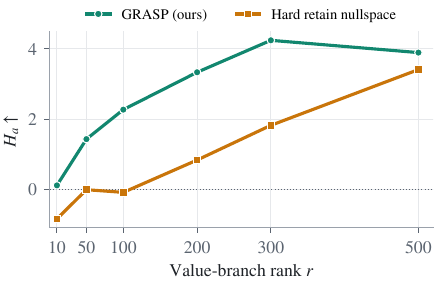}
\caption{\textbf{Subspace rank ablation} on artistic styles ($K=100$): $H_a$ of GRASP vs.\ hard retain nullspace at equal value-branch rank $r$.}
\label{fig:ablation_curves}
\vspace{-0.12in}
\end{figure}

GRASP's gains stem from \emph{where} the editable subspace is placed, not its rank. At equal rank $r$ (Figure~\ref{fig:ablation_curves}), GRASP beats the hard nullspace everywhere; the latter stays at $H_a\le0$ up to $r=100$.

\section{Conclusion}
\label{sec:conclusion}

We showed that the editable subspace, rather than the least-squares objective, governs closed-form concept erasure by fixing both reachable target energy and exposed retain energy. To overcome the target-blindness of retain nullspaces, we proposed GRASP, which selects the editable subspace via a generalized Rayleigh quotient between target and retain moments. GRASP remains closed-form and training-free, edits SD v1.4 and FLUX.1-schnell in seconds, and achieves strong erasure--retention trade-offs across styles, identities, cross-domain concepts, and nudity. More broadly, our results show that choosing \emph{where} weights may change is as critical as choosing \emph{how} they change.

% \clearpage
\section*{LLM Usage Statement}
\label{sec:llm_statement}

Claude (Anthropic) was used in a limited, assistive capacity during the preparation of this work. Its use was restricted to helping debug the implementation of the editing and evaluation scripts, flagging potential code issues, and checking grammar and phrasing in selected portions of the manuscript. Every suggestion was independently reviewed, verified, and, where adopted, rewritten by the authors.

The research problem, the analysis of the editable subspace, the formulation of GRASP and its ratio-trace criterion, all theoretical results and their proofs, the closed-form derivations, the implementation, and the design, execution, and analysis of all experiments on Stable Diffusion and FLUX were carried out by the authors. No LLM was used to generate or modify experimental results, to produce or check the mathematical derivations, or to formulate the paper's scientific contributions and conclusions. No LLM is part of the proposed method or of the evaluation pipeline. The authors take full responsibility for the accuracy, originality, and integrity of the entire manuscript.
{
    \small
    \bibliographystyle{ieeenat_fullname}
    \bibliography{main}
}

% Appendix: compiled separately from supp.tex (CVPR supplementary material).

% \input{sec/7_appendix}

\end{document}